\documentclass[11pt]{article}
\usepackage[T1]{fontenc}
\usepackage[utf8]{inputenc}
\usepackage{mathptmx}
\usepackage[letterpaper,margin=1in]{geometry}
\usepackage{microtype}
\usepackage{amsmath,amssymb}
\usepackage{graphicx}
\usepackage{array,booktabs}
\usepackage[font=small,labelfont=bf]{caption}
\usepackage{enumitem}
\usepackage[numbers,sort&compress]{natbib}
\usepackage{xcolor}
\usepackage[hyphens]{url}
\usepackage[colorlinks=true,allcolors=blue!50!black]{hyperref}
\setlist[itemize]{topsep=4pt,itemsep=4pt,parsep=0pt}
\hypersetup{pdftitle={Do Adversarially Robust Models Produce Better Explanations? An Empirical Study of Spatial Grounding and Explanation Stability},pdfauthor={Mohsen Goshadehroo, Hossein Ranjbar, Mohammad Hossein Fazli}}

\title{\bfseries Do Adversarially Robust Models Produce Better Explanations?\\ An Empirical Study of Spatial Grounding\\ and Explanation Stability}
\author{%
Mohsen Goshadehroo\textsuperscript{1,}\thanks{Corresponding author: \href{mailto:m_goshadroo@atu.ac.ir}{m\_goshadroo@atu.ac.ir}}
\qquad Hossein Ranjbar\textsuperscript{2}
\qquad Mohammad Hossein Fazli\textsuperscript{3}\\[8pt]
{\normalsize \textsuperscript{1}Allameh Tabataba'i University, Tehran, Iran}\\
{\normalsize \textsuperscript{2}Universit\'e Paris-Saclay, France}\\
{\normalsize \textsuperscript{3}Sharif University of Technology, Tehran, Iran}\\[6pt]
{\small m\_goshadroo@atu.ac.ir, hossein.ranjbar@universite-paris-saclay.fr, mh\_fazlikhalaf@mech.sharif.edu}}
\date{}

\begin{document}
\maketitle

\begin{abstract}
Accuracy under adversarial attack does not reveal whether a
classifier's explanations highlight annotated foreground regions
or remain consistent when the input is perturbed. This study
examines how predictive robustness relates to spatial grounding
and explanation stability by comparing one standard and five
adversarially robust pretrained ImageNet classifiers. We evaluate
the six classifiers on 4,097 ImageNet-S300 validation images with
pixel-level foreground masks. We measure classification accuracy
on clean images and under projected gradient descent (PGD)
attacks at perturbation budgets of $\varepsilon=2/255$, $4/255$
and $8/255$. For the explanation analysis, we compare clean
images with images perturbed at the same three budgets. We compute Integrated Gradients,
gradient-weighted class activation mapping (Grad-CAM), and
Occlusion maps for the ground-truth class. Spatial grounding
measures how closely attribution maps align with annotated
foreground, while explanation stability measures the similarity
between clean and attacked maps. All five robust classifiers
show higher mean stability than the standard classifier across
all three methods, stability metrics and budgets. As the budget
increases from $2/255$ to $8/255$, mean Grad-CAM cosine
similarity decreases from 0.75 to 0.62 for the standard
classifier but stays above 0.87 for every robust classifier. Mean
Grad-CAM foreground attribution mass decreases from 0.53 on clean
images to 0.41 at $\varepsilon=8/255$ for the standard classifier
but stays above 0.56 for every robust classifier. The grounding advantage is smaller and less
consistent on clean images. Differences in architecture and
training prevent us from attributing these results solely to
adversarial training.
\end{abstract}


\section{Introduction}

Deep neural networks (DNNs) have achieved strong performance across a range of tasks, including image classification. Their predictions, however, offer limited insight into which parts of an image influence a class score. This has motivated research on post-hoc attribution methods that highlight the regions associated with model outputs. A separate concern is that small, deliberately constructed input perturbations can cause a classifier to make incorrect predictions \cite{r1,r2}. Together, these concerns motivate examining not only how well classifiers perform under attack, but also whether their attributions overlap annotated foreground regions and remain consistent when the input is perturbed.

The AutoAttack ensemble~\cite{aa} is used by
RobustBench~\cite{r3} to evaluate classifiers under
specified threat models. In parallel, interpretability research has produced complementary methods for examining the spatial evidence associated with a class score. Integrated Gradients (IG) attributes the output to input features \cite{r4}, gradient-weighted class activation mapping (Grad-CAM) uses convolutional activations and target-specific gradients to produce a localization map \cite{r5}, and Occlusion assesses how the output changes when regions of the input are covered \cite{r6}. These approaches make it possible to compare predictive performance and attribution behavior on the same images.

An important question at the intersection of these research areas is whether adversarially robust models also produce explanations with greater foreground overlap and stability. Prior work has reported differences in the representations learned by standard and robust classifiers \cite{r2,r7}. Other studies have examined the relationship between distance to the decision boundary and input--saliency alignment \cite{r8}, or investigated how local boundary geometry can affect gradient-based attributions \cite{r9}. Two complementary properties are relevant to this question. Spatial grounding measures the agreement of an attribution map with an external foreground mask. Explanation stability measures the similarity between attribution maps for clean and perturbed versions of the same image. These properties need not coincide: an explanation can remain stable while consistently highlighting an irrelevant region, or it can be well grounded on a clean image yet change substantially under a small perturbation.

Prior studies \cite{r2,r7,r8,r9} typically examine one aspect of explanation behavior at a time, such as the perceptual structure of robust representations or the alignment of gradients with the input or the decision boundary. They do not show whether robust classifiers released for general use provide explanations that are both well grounded and stable. This study therefore asks whether adversarially robust
classifiers produce explanations that align more closely
with annotated foreground and remain more stable under
attack than those of a standard classifier.

We compare six classifiers pretrained on ImageNet \cite{imagenet}, comprising one standard model and five robust models, on an adapted 300-class task using 4,097 validation images from ImageNet-S300 \cite{r10}. All classifiers are evaluated using the same images, label mapping, preprocessing, and attack settings. Classification performance is measured on clean inputs and under $\ell_\infty$-bounded projected gradient descent (PGD) attacks \cite{r1} with perturbation budgets of $\varepsilon$ = 2/255, 4/255, and 8/255. Integrated Gradients, Grad-CAM, and Occlusion are evaluated on clean inputs and on inputs perturbed at the same three budgets, using the ground-truth class as the explanation target.

All five robust classifiers produced higher mean explanation stability than the standard baseline for every attribution method, stability metric and attack budget. Under attack, they also showed better spatial grounding on nearly all measures, whereas on clean images their grounding advantage was smaller and less consistent. Among the robust classifiers, the model with the highest adversarial accuracy did not lead every explanation metric. Because the models differ in architecture and training, these results describe associations rather than causal effects of adversarial training.

The main contributions of this work are as follows:

\begin{itemize}

\item

A comparison of one standard and five adversarially robust
pretrained ImageNet classifiers under a single evaluation
protocol, using the same 4,097 ImageNet-S300 validation images,
attribution methods and explanation target for every model, on
clean inputs and under PGD attacks at three budgets
($2/255$, $4/255$ and $8/255$).

\item

A separate assessment of spatial grounding against pixel-level foreground masks and of explanation stability between clean and attacked attribution maps, for Integrated Gradients, Grad-CAM, and Occlusion.

\item

Empirical evidence that robust models produce more stable explanations for every method, metric and attack budget and better-grounded explanations under attack, whereas their grounding advantage on clean images is smaller and less consistent.

\end{itemize}

The remainder of this paper is organized as follows. Section~\ref{sec:related} reviews related work, Section~\ref{sec:method} describes the dataset, models, attacks, and evaluation metrics, Section~\ref{sec:results} presents the results, Section~\ref{sec:discussion} discusses their implications and limitations, and Section~\ref{sec:conclusion} concludes the paper.

\section{Related Work}\label{sec:related}

\subsection{Adversarial Robustness}

Madry et al. \cite{r1} formulated adversarial training as a robust optimization problem in which model parameters are optimized against adversarially perturbed inputs. Tsipras et al. \cite{r2} showed that standard accuracy and adversarial robustness can be in tension and reported differences between standard and robust representations. These studies motivate examining properties beyond clean accuracy when comparing pretrained classifiers.

The robust checkpoints evaluated here represent different training approaches. Wong et al. \cite{r11} investigated efficient adversarial training with randomly initialized single-step perturbations and identified catastrophic overfitting as an important failure mode. Salman et al. \cite{r12} examined the transferability of adversarially robust ImageNet representations and reported improved performance on a suite of downstream classification tasks. Chen and Lee \cite{r13} explored data filtering as a means of reducing the computational cost of adversarial training. These methods were developed to improve robustness, efficiency, or transfer rather than explanation behavior, which makes their released checkpoints a natural subject for examining how explanations vary across pretrained models.

RobustBench \cite{r3} provides a common framework for robustness assessment and access to pretrained checkpoints, using AutoAttack for its principal evaluations. Its model collection makes the present comparison possible. Our measurements, however, use an adapted 300-class task and a specified PGD configuration rather than reproducing the original RobustBench benchmark.

\subsection{Post-hoc Attribution Methods and Their Evaluation}

Post-hoc attribution methods examine the input regions associated with a model output at different representational levels. Sundararajan et al. \cite{r4} introduced Integrated Gradients, guided by the axioms of sensitivity and implementation invariance. Selvaraju et al. \cite{r5} introduced Grad-CAM, which produces class-specific localization maps from convolutional feature maps and their gradients. Perturbation-based attribution offers a complementary perspective: Zeiler and Fergus \cite{r6} investigated occlusion sensitivity by systematically covering image regions and observing changes in classifier output, although implementations differ in replacement value, window size, and stride.

The development of attribution methods has been accompanied by scrutiny of their evaluation. Adebayo et al. \cite{r14} showed that visual inspection alone can be misleading, as some saliency methods produced similar outputs even after model parameters or training labels were randomized. Faithfulness, that is, whether highly attributed regions actually drive the prediction, is commonly assessed by removing or perturbing input regions in order of attribution and tracking the change in the output \cite{r17,r18}, or by retraining the model after the most important features have been removed \cite{r19}.

A separate line of work concerns the sensitivity of explanations to input perturbations. Ghorbani et al. \cite{r15} showed that small changes to an input can substantially alter its interpretation while preserving the predicted label. Alvarez-Melis and Jaakkola \cite{r20} found that widely used interpretability methods can be unstable under small input changes, and Dombrowski et al. \cite{r21} showed that explanations can be manipulated by nearly imperceptible perturbations that keep the output approximately constant, relating this vulnerability to the geometry of the network. Yeh et al. \cite{r22} proposed objective measures of explanation infidelity and sensitivity, and Chen et al. \cite{r23} introduced robust attribution regularization to stabilize attributions during training. These studies establish that the consistency of a prediction and the consistency of its explanation must be assessed separately. Some of these studies optimize perturbations to change an explanation, whereas the present study measures how explanations change under attacks on the classification loss.

These concerns motivate evaluating explanations along more than one dimension. In this study, agreement with segmentation-derived foreground masks provides an external spatial reference, and the similarity between clean and adversarial attribution maps measures consistency; neither is treated as a complete test of faithfulness.

\subsection{Relationships Between Adversarial Robustness and Explanation Behavior}

Several studies have linked adversarial robustness to changes in learned representations and their visual interpretation. Tsipras et al. \cite{r2} reported that robust representations can align more closely with salient input characteristics and human perception, and Engstrom et al. \cite{r7} showed that robust optimization acts as a prior that supports the visualization, inversion, and manipulation of salient input features. Ilyas et al. \cite{r24} attributed adversarial vulnerability to features that are predictive but non-robust, which motivates testing whether robust classifiers emphasize features aligned with human annotations. Kim et al. \cite{r25} reported that adversarially trained models yield more interpretable loss gradients, and Srinivas et al. \cite{r26} explained the perceptual alignment of robust model gradients through off-manifold robustness.

Theoretical work has investigated conditions under which robustness and explanation behavior are related. Etmann et al. \cite{r8} related the distance to the decision boundary to the alignment between an input and its saliency map, establishing the connection for linear models and showing how it can weaken for nonlinear ones. Wang et al. \cite{r9} connected attribution behavior to local decision-boundary geometry, arguing that smoother boundaries improve the alignment of input gradients with nearby boundary normals. Tan and Tian \cite{r27} derived bounds on the local sensitivity of several explanation methods under regularity assumptions. Their bound for IG additionally requires a smooth model. They also identified a potential trade-off between robustness and faithfulness when smoothing the model. These bounds do not directly predict the behavior of Grad-CAM or Occlusion under our PGD protocol.

Another line of work modifies training to influence both robustness and interpretability. Ross and Doshi-Velez \cite{r16} regularized input gradients and reported improved resistance to transferred adversarial examples together with more interpretable gradients. Boopathy et al. \cite{r28} showed that promoting robust interpretations, without adversarial loss minimization, can improve adversarial robustness, and Mangla et al. \cite{r29} used dataset annotations such as bounding boxes and segmentation masks as weak saliency maps to improve robustness. In a recent preprint, Chen et al. \cite{r30} combined adversarial training with explanation-guided learning, noting that a model can maintain stable attributions under attack while still relying on spurious features. In a separate preprint, Bhusal et al. \cite{r31} reported that adversarial training yields sparser and more input-stable saliency maps but can degrade output-side stability, so that explanations change even when predictions do not, and proposed feature-map smoothing to mitigate this effect.

Nourelahi et al.~\cite{r32} compared nine attribution methods
across twelve ImageNet classifiers. Robust convolutional neural
networks (CNNs) achieved higher explainability scores for
gradient-based methods. The authors found no comparable
advantage for CAM-based or perturbation-based methods.
Santos et al.~\cite{r33} found that adversarial training changed
attribution maps across all methods they examined and compared
foreground and background attribution to evaluate these methods.
Baniecki and Biecek~\cite{r34} surveyed attacks on explanations
and defenses against them.

Table~\ref{tab:prior} summarizes how the present evaluation builds on these studies. We ask whether overlap with an external foreground mask and consistency under classification attacks coincide when the images, class targets and perturbation budgets are held fixed across methods.

\begin{table}[tbp]
\centering
\caption{Selected related studies and their relationship to the evaluation.}
\label{tab:prior}
\footnotesize
\begin{tabular}{@{}p{.21\textwidth}p{.345\textwidth}p{.38\textwidth}@{}}
\toprule
Study & Evaluation focus & Relevance to this comparison\\ \midrule
Wang et al. \cite{r9} & Boundary geometry and gradient alignment & Motivates checking localization against annotations.\\[3pt]
Ghorbani et al. \cite{r15} & Explanation changes with the predicted label held fixed & Our attack optimizes classification loss and can change the label.\\[3pt]
Nourelahi et al. \cite{r32} & Attribution scores across methods and classifiers & We compare foreground overlap and paired map similarity within each method.\\[3pt]
Santos et al. \cite{r33} & Foreground and background attribution under different training regimes & We track foreground overlap on both clean and attacked inputs for six frozen checkpoints.\\[3pt]
Present study & Three methods, all explaining the same ground-truth class & We measure stability and grounding on the same image set under model-specific attacks.\\ \bottomrule
\end{tabular}
\end{table}

\section{Methodology}\label{sec:method}

\subsection{Study Design}

This study examines the association between adversarial robustness and two properties of post-hoc explanations: spatial grounding and stability under adversarial perturbation. Six pretrained ImageNet classifiers are evaluated on the same adapted 300-class task. All pretrained parameters remain fixed; no classifier is trained or fine-tuned on the evaluation data.

The evaluation has two stages. First, classification performance is measured on clean images and under projected gradient descent (PGD) attacks \cite{r1} at three perturbation budgets. Second, IG \cite{r4}, Grad-CAM \cite{r5}, and Occlusion \cite{r6} explanations are computed for clean images and for images attacked at the same three budgets. Spatial grounding measures how much of each attribution map falls on annotated foreground, and explanation stability measures the similarity between the maps of a clean image and its attacked version.

The models differ in architecture and training procedure. The comparison therefore characterizes associations between robustness and explanation behavior; it does not isolate the causal effect of adversarial training. All classifiers use the same source images, label mapping,
preprocessing, and attack settings. We generate adversarial
examples separately for each classifier.

\subsection{Evaluation Dataset and Adapted Classification Task}

The evaluation set contains 4,097 ImageNet validation images spanning the 300 categories of ImageNet-S300 \cite{r10}, each with a pixel-level segmentation annotation. The validation images are matched to their ImageNet-S300 category assignments and segmentation annotations. We use the category order in \nolinkurl{ImageNetS_categories_im300.txt}. Each row in \nolinkurl{ImageNetS_im300_mapping_validation.txt} gives an image's original ImageNet folder and its ImageNet-S300 folder, and the latter defines the image label. Every S300 category is itself an ImageNet class, so we look up its synset in the canonical ImageNet class index. The 300 resulting indices are distinct. This construction does not fit parameters to predictions or masks.

The pretrained networks produce logits for the 1,000 ImageNet classes. To evaluate them in the 300-class label space, a fixed adapter selects the logit of the ImageNet class that corresponds to each S300 category. Let $g(c)$ denote the ImageNet class index of category $c$. The adapted logit is

\begin{equation}
\tilde z_c(x)=z_{g(c)}(x),\quad c=1,\ldots,300,
\end{equation}

where $z_j(x)$ is the original ImageNet logit, and the predicted category is

\begin{equation}
\hat y(x)=\arg\max_c\tilde z_c(x).
\end{equation}

This deterministic transformation introduces no trainable parameters. Classification, adversarial optimization, and explanation generation all operate on the adapted model. The reported accuracies therefore describe the adapted 300-class task and are not directly comparable with results on the original 1,000-class ImageNet benchmark.

\subsection{Pretrained Models and Input Processing}

The evaluated models comprise a standard ResNet-50 \cite{r37} baseline and five robust checkpoints: Wong2020Fast \cite{r11}, Engstrom2019Robustness \cite{r36}, Salman2020Do\_R50 \cite{r12}, Salman2020Do\_50\_2 \cite{r12}, and Chen2024Data\_WRN\_50\_2 \cite{r13}. The first three robust checkpoints use the ResNet-50 architecture, and the latter two use Wide ResNet-50-2 (WRN) \cite{r38}. All six checkpoints, including Standard\_R50, are loaded through the RobustBench ImageNet $\ell_\infty$ configuration \cite{r3}. In the remainder of the paper, the models are referred to as Standard R50, Wong, Engstrom, Salman R50, Salman WRN, and Chen WRN. All models are evaluated in inference mode with fixed weights.

Images are converted to RGB, resized so that the shorter side is 256 pixels, center-cropped to $224\times224$, and scaled to [0, 1]. Perturbation budgets and attribution baselines are defined in this input space; any normalization internal to a loaded model remains part of its forward computation. Segmentation annotations undergo the same resizing and cropping, using nearest-neighbor interpolation to preserve discrete labels.

\subsection{Foreground Masks}

Spatial grounding is evaluated against a binary, class-agnostic foreground mask. Each RGB-encoded annotation is decoded into an integer label

\begin{equation}
L(p)=R(p)+256\,G(p),
\end{equation}

and the foreground mask is defined as

\begin{equation}
M(p)=\mathbf{1}\{0<L(p)<1000\}.
\end{equation}

Label 0 denotes background and label 1000 denotes ignored regions; all labels from 1 to 999 are treated as foreground, whether or not they correspond to the explanation target. Ignored regions are assigned to the nonforeground class but remain in the evaluation domain, so they contribute to total attribution mass and to overlap calculations in the same way as other nonforeground pixels. The same mask is used for the clean and attacked versions of each image. Across the 4,097 images, the mean foreground fraction was 0.4023 with a sample standard deviation of 0.2711. This is the expected foreground mass for a spatially uniform positive map.

\subsection{Clean and Adversarial Classification}

Classification performance is summarized by accuracy, balanced accuracy (the mean recall over ground-truth classes), the macro-averaged $F_1$ score, and the multiclass Matthews correlation coefficient (MCC). Classes for which $F_1$ is undefined contribute a score of zero to the macro average.

Adversarial examples are generated with an untargeted $\ell_\infty$-bounded PGD attack \cite{r1} against the adapted classifier, which maximizes the cross-entropy loss with respect to the ground-truth S300 label. The evaluated budgets are

\begin{equation}
\varepsilon\in\left\{\frac{2}{255},\frac{4}{255},\frac{8}{255}\right\}.
\end{equation}

Each attack starts from one random initialization,

\begin{equation}
x^{(0)}=\operatorname{clip}_{[0,1]}(x+\delta_0),\quad \delta_0\sim\mathcal U(-\varepsilon,\varepsilon),
\end{equation}

followed by ten gradient steps with step size $\alpha=\varepsilon/4$:

\begin{equation}
x^{(t+1)}\!=\!\Pi_{[0,1]\cap B_\infty(x,\varepsilon)}\!\left[x^{(t)}+\alpha\,\operatorname{sign}\!\left(\nabla_{x^{(t)}}\mathcal L\bigl(\tilde z(x^{(t)}),y\bigr)\right)\right],
\end{equation}

where $B_\infty(x,\varepsilon)$ is the permitted perturbation region. The final iterate is used as the adversarial example. We evaluate classification accuracy and explanations at all three
perturbation budgets. The fixed PGD settings allow us to compare classifiers,
but they do not establish worst-case robustness. Stronger attacks,
such as the AutoAttack ensemble~\cite{aa} used by
RobustBench~\cite{r3}, may yield lower robust accuracies.

\subsection{Explanation Generation}

The explanation analysis covers the same three perturbation
budgets as the classification analysis. We report
$\varepsilon=4/255$ in most detail because it matches the
$\ell_\infty$ perturbation budget used by RobustBench for
ImageNet~\cite{r3}. For each classifier and budget, we used the
same PGD-perturbed images for all three attribution methods,
holding the perturbation fixed across methods.

All explanations target the ground-truth S300 class for both clean and attacked inputs, and the target is not changed when an attack alters the prediction. Explanations are computed for every image, without filtering by prediction correctness or attack success. Under attack, each map therefore describes the evidence a model assigns to the correct class, whether or not the attack changed its prediction. Differences in prediction outcomes may contribute to differences in attacked explanations.

\subsubsection{Integrated Gradients}

IG is computed for the adapted target logit with an all-zero (black) baseline and 32 integration steps. Channel attributions are combined into a spatial map by summing their absolute values:

\begin{equation}
A_{\mathrm{IG}}(p)=\sum_{k=1}^3|a_k(p)|.
\end{equation}

The map therefore represents attribution magnitude and does not distinguish positive from negative contributions. With a zero baseline, pixels close to black receive little attribution; this property applies equally to all models.

\subsubsection{Grad-CAM}

Grad-CAM is computed at the last convolutional layer of each network, namely the final convolution of the last bottleneck block, which occupies the same position in all six models. Negative contributions are removed with a ReLU, and the resulting map is upsampled to $224\times224$ by bilinear interpolation.

\subsubsection{Occlusion}

Occlusion uses a $32\times32$ window covering all three color channels, a stride of 16 pixels, and a zero-valued replacement. Channel attributions are clipped at zero before summation:

\begin{equation}
A_{\mathrm{Occ}}(p)=\sum_{k=1}^3\max\!\bigl(a_k(p),0\bigr).
\end{equation}

Because of the window size and stride, Occlusion maps are coarser than IG maps and are constant within $16\times16$ cells.

For all three methods, maps are computed in single precision, and non-finite and negative values are set to zero. No additional normalization, such as min--max or unit-sum scaling, is applied before evaluation, because every grounding and stability metric used here is either invariant to a positive rescaling of the maps or includes its own normalization. For visualization only, each map is scaled by its 99th-percentile value and clipped to [0, 1]. If the percentile is zero, the display routine uses the maximum instead, with a minimum divisor of $10^{-8}$.

\subsection{Spatial Grounding Metrics}

Let $\Omega$ denote the $224\times224$ pixel domain, $A(p)\ge 0$ an attribution map, $M(p)\in\{0,1\}$ the foreground mask, and $F=\{p:M(p)=1\}$ the foreground region.

\subsubsection{Attribution mass in foreground}

The fraction of attribution assigned to the foreground is

\begin{equation}
\operatorname{Mass}(A,M)=\frac{\sum_{p\in\Omega}A(p)\,M(p)}{\sum_{p\in\Omega}A(p)},
\end{equation}

which is set to zero when the total attribution is zero.

\subsubsection{Pointing game}

Adapting the pointing game of \cite{r35}, let $p^\star=\arg\max_{p\in\Omega}A(p)$. The pointing-game hit is

\begin{equation}
\operatorname{Hit}(A,M)=M(p^\star),
\end{equation}

and the reported value, the pointing-game hit rate, is the proportion of images whose maximum-attribution pixel lies in the foreground. Unlike the original formulation \cite{r35}, we use no tolerance margin and count a hit on any annotated foreground class. We average the binary hits across images.

\subsubsection{Top-fraction intersection over union (IoU)}

For $q\in\{0.10,0.20,0.30\}$, let $T_q(A)$ contain the $\lceil q|\Omega|\rceil$ pixels with the highest attribution. Then

\begin{equation}
\operatorname{IoU}_q(A,M)=\frac{|T_q(A)\cap F|}{|T_q(A)\cup F|}.
\end{equation}

These sets are selected by rank rather than by a fixed threshold, so their size is the same for every image and method.

For a tied maximum, NumPy's \emph{argmax} selects the first occurrence in flattened pixel order. For the top fraction, we use \emph{argpartition} and retain exactly $\lceil q|\Omega|\rceil$ indices. The implementation does not guarantee a particular ordering among equal values at the cutoff. This distinction matters for Occlusion, whose constant-valued cells may span the cutoff. On an all-zero map, the pointing game selects the first pixel and the selected top set carries no evidence of spatial preference. Appendix~\ref{app:counts} examines the effects of ties. A uniformly random point hits foreground with probability $|F|/|\Omega|$. We therefore compare models on the same images.

\subsection{Explanation Stability Metrics}

Stability is evaluated between the clean map $A$ and the corresponding attacked map $A^{\mathrm{adv}}$ at each budget, for the same model, attribution method, image, and ground-truth target.

\subsubsection{Cosine similarity}

With $a$ and $b$ the flattened maps,

\begin{equation}
\operatorname{Cos}(a,b)=\frac{a^\top b}{\lVert a\rVert_2\,\lVert b\rVert_2},
\end{equation}

which is undefined when either map is zero everywhere.

\subsubsection{Spearman correlation}

Spearman's rank correlation is computed between the flattened pixel values of the two maps; it is undefined when either map is constant.

\subsubsection{Top-10\% Jaccard similarity}

Agreement between the most highly attributed pixel sets is

\begin{equation}
\operatorname{Jaccard}_{10}=\frac{|T_{0.10}(A)\cap T_{0.10}(A^{\mathrm{adv}})|}{|T_{0.10}(A)\cup T_{0.10}(A^{\mathrm{adv}})|}.
\end{equation}

These metrics quantify the consistency of attribution structure under attack; they do not by themselves establish spatial correctness or faithfulness. Because the three methods produce maps at different spatial resolutions, stability values are compared across models within each method rather than across methods.

\subsection{Implementation and Reporting}

The pipeline consists of separate stages for dataset preparation, clean classification, each attack budget, and each attribution method. Adversarial perturbations and clean attribution maps are cached in half precision (float16); cached perturbations are converted to single precision and projected back onto the permitted region before use. Stability is therefore computed between clean maps retrieved from this cache and newly computed adversarial maps, whereas clean grounding scores are computed before caching. We used PyTorch 2.13.0 on NVIDIA H100 GPUs, RobustBench 1.1, and Captum 0.9.0 \cite{cap} for IG, LayerGradCam and Occlusion. The base seed is 20260829. For image index $i$ (zero based), the attack seed is the base seed plus $10{,}000(255\varepsilon)+i$.

Grounding and stability metrics are computed per image and summarized by their mean and sample standard deviation across images. These standard deviations describe variation across images, not across training runs or random seeds. Undefined similarity values are excluded from the corresponding means, so the number of contributing images can differ between stability metrics. Main comparisons use observed means. Appendix~\ref{app:counts} gives conservative simultaneous intervals for paired differences on clean and PGD-4/255 inputs where every image contributes. Appendix~\ref{app:class} gives model-specific accuracy intervals. These marginal intervals do not test differences between classifiers evaluated on the same images.

\section{Results}
\label{sec:results}

This section reports the predictive performance and explanation behavior of the six evaluated
classifiers. Classification was evaluated on clean images and under PGD attacks with perturbation
budgets of \(2/255\), \(4/255\), and \(8/255\). Explanation analyses were conducted on clean images and their
attacked counterparts at all three budgets using Integrated Gradients, Grad-CAM, and Occlusion. All
attribution maps were generated for the ground-truth class. Spatial grounding was evaluated using
attribution mass inside the segmentation mask, pointing-game hit rate, and intersection over union
(IoU) at the top 10\%, 20\%, and 30\% of attribution values. Explanation stability was measured
using cosine similarity, Spearman correlation, and top-10\% Jaccard similarity between the clean and
adversarial attribution maps. The standard deviations reported in Tables~\ref{tab:results-2}--\ref{tab:results-4}
are sample standard deviations across images or valid clean--adversarial image pairs; they describe
between-image dispersion, not variation across training runs.

\subsection{Classification Performance}
\label{sec:classification-results}

Table~\ref{tab:results-1} summarizes classification accuracy under clean and adversarial conditions.
Standard R50 achieved the highest clean accuracy, at 90.07\%, but its performance
decreased to 0.15\% under PGD-\(2/255\), 0.05\% under PGD-\(4/255\), and 0.02\% under PGD-\(8/255\). This sharp decline confirms
that high clean accuracy does not imply resistance to adversarial perturbations.

All adversarially trained models retained substantially higher accuracy under attack.
Chen WRN achieved the highest adversarial accuracy at all three perturbation
levels, reaching 75.59\% under PGD-\(2/255\), 64.73\% under PGD-\(4/255\), and 40.37\% under
PGD-\(8/255\). At PGD-\(8/255\), it was followed by Salman WRN at 33.20\%,
Salman R50 at 31.97\%, Engstrom at 24.55\%, and Wong at 22.89\%;
Standard R50 achieved 0.02\%. At PGD-\(4/255\), Salman WRN and Salman R50
achieved 61.09\% and 58.19\%, respectively, followed by Engstrom at 52.43\% and
Wong at 45.89\%.

The balanced accuracy, macro-averaged $F_1$ score, and Matthews correlation coefficient followed the
same general ordering as classification accuracy. The exception was on clean images, where Chen WRN
exceeded Salman WRN in balanced accuracy and macro-averaged $F_1$ score despite slightly lower accuracy.

\begin{figure}[!t]
\centering
\includegraphics[width=.485\textwidth,height=.32\textheight,keepaspectratio]{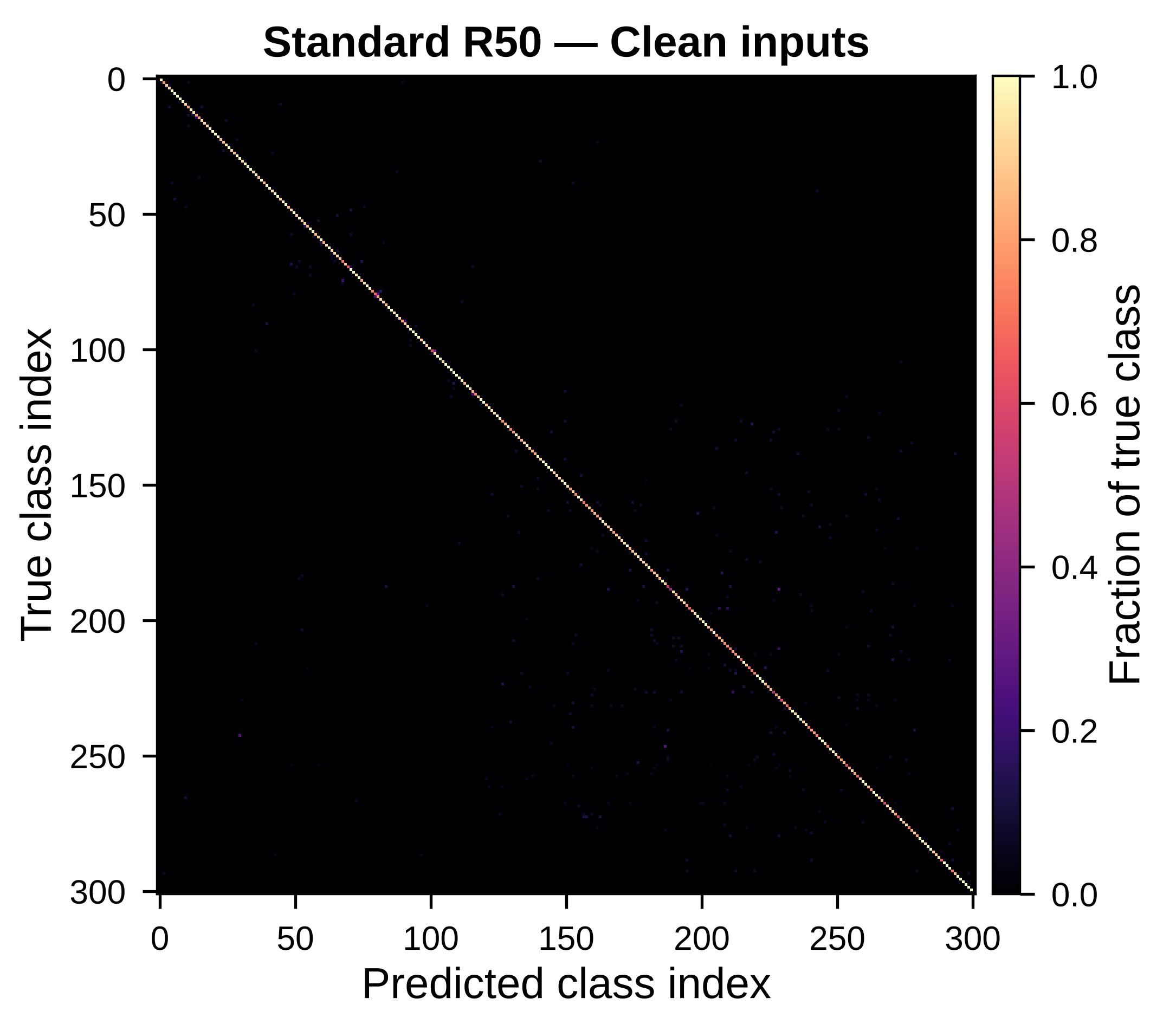}\hfill\includegraphics[width=.485\textwidth,height=.32\textheight,keepaspectratio]{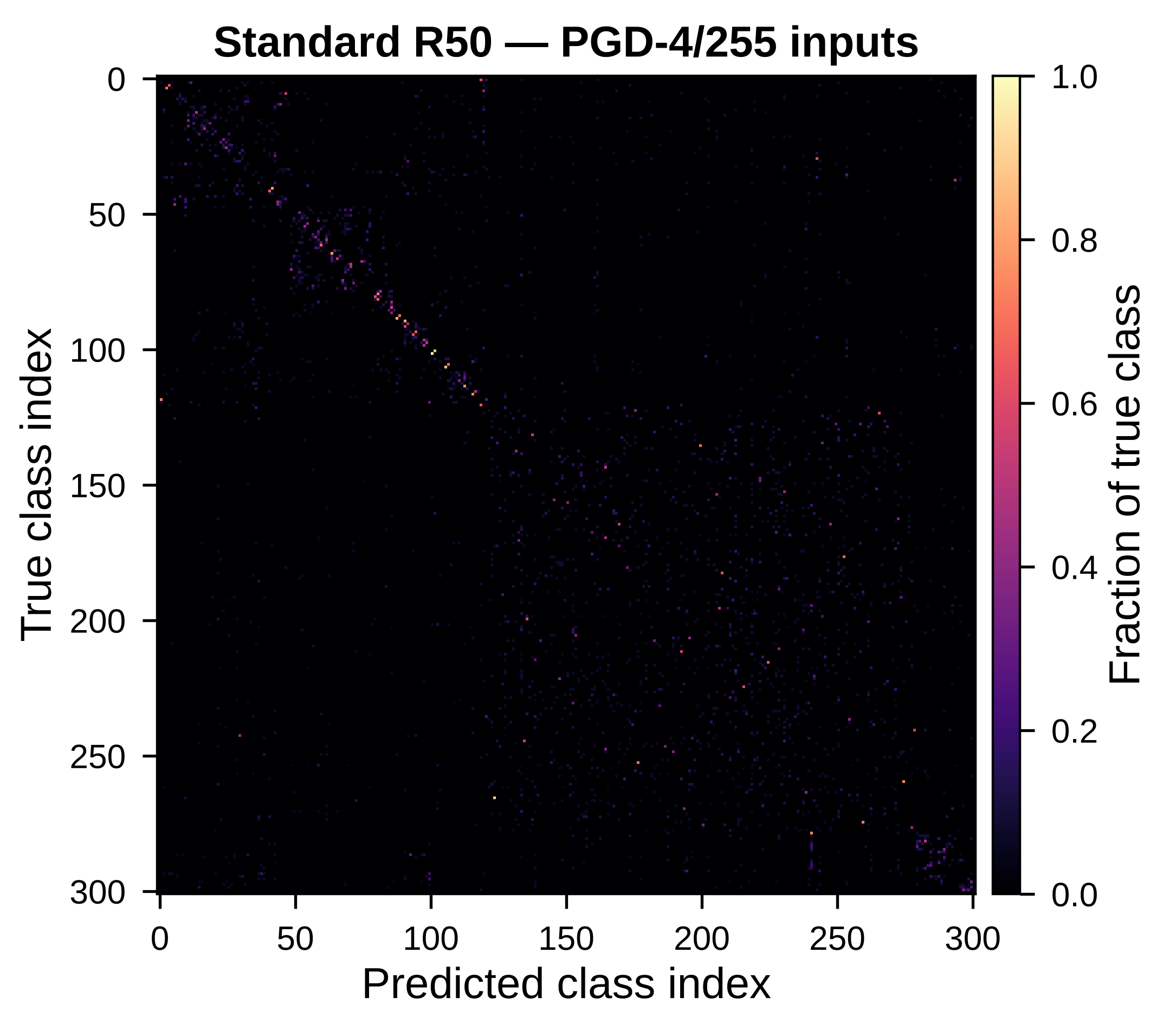}
\par\smallskip
\includegraphics[width=.485\textwidth,height=.32\textheight,keepaspectratio]{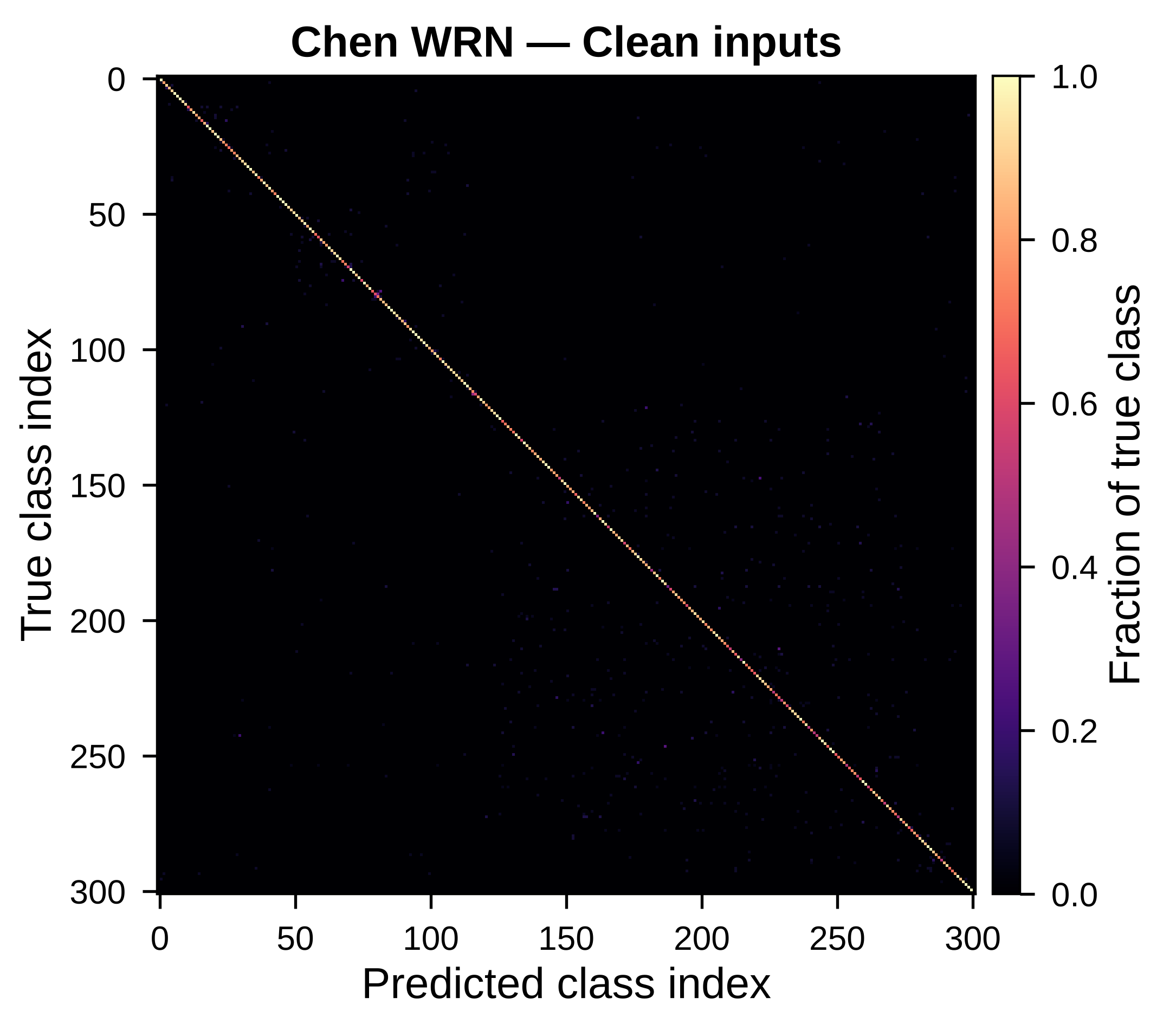}\hfill\includegraphics[width=.485\textwidth,height=.32\textheight,keepaspectratio]{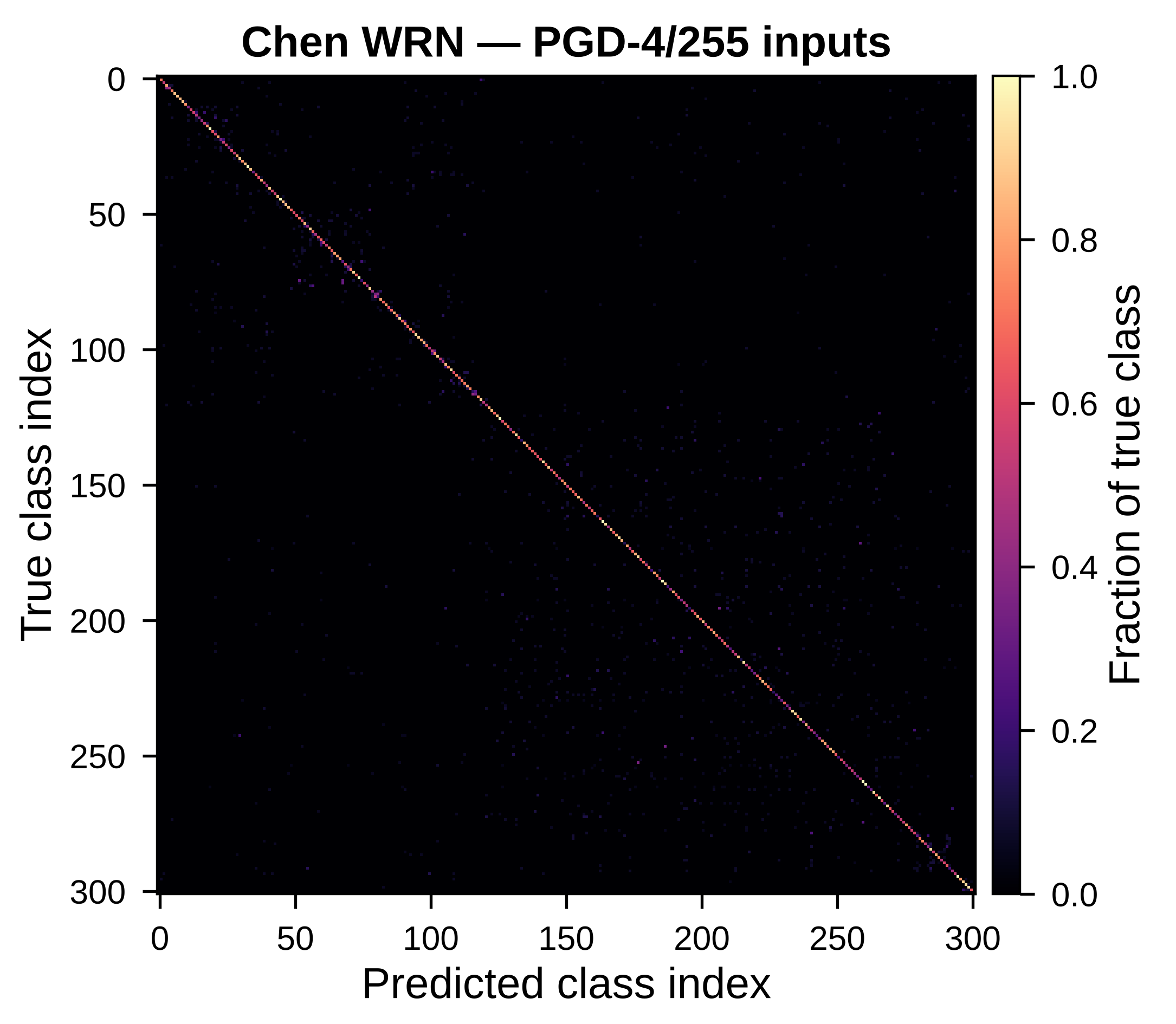}
\caption{Confusion matrices for Standard R50 (top) and Chen WRN (bottom). Clean predictions appear at left and PGD-$4/255$ predictions at right. Each row is divided by the number of images of its true class.}
\label{fig:confusion-matrices}
\end{figure}

\begin{table}[tbp]
\centering
\caption{Classification accuracy (\%) on clean and adversarial images.}
\label{tab:results-1}
\footnotesize
\setlength{\tabcolsep}{7pt}
\begin{tabular}{@{}lrrrr@{}}
\toprule
\textbf{Model} & \textbf{Clean} & \textbf{PGD-\(2/255\)} & \textbf{PGD-\(4/255\)} & \textbf{PGD-\(8/255\)} \\
\midrule
Standard R50 & \textbf{90.07} & 0.15 & 0.05 & 0.02 \\
Wong & 71.71 & 59.63 & 45.89 & 22.89 \\
Engstrom & 79.67 & 66.80 & 52.43 & 24.55 \\
Salman R50 & 80.45 & 70.22 & 58.19 & 31.97 \\
Salman WRN & 83.84 & 73.57 & 61.09 & 33.20 \\
Chen WRN & 83.79 & \textbf{75.59} & \textbf{64.73} & \textbf{40.37} \\
\bottomrule
\end{tabular}
\end{table}
Figure~\ref{fig:confusion-matrices} shows row-normalized confusion matrices for Standard R50 and Chen WRN. Under PGD-\(4/255\), only two predictions of Standard R50 lie on the diagonal. The points next to it are errors between neighboring classes in the WordNet order, such as hare and wood rabbit. Appendix~\ref{app:class} reports the remaining classification metrics.

\subsection{Spatial Grounding on Clean Images}
\label{sec:clean-grounding-results}

Table~\ref{tab:results-2} reports the agreement between clean-image attribution maps and the
ImageNet-S segmentation masks. At the precision displayed in this table, robust checkpoints exceeded Standard R50 in 58 of 75 comparisons (five checkpoints, three methods and five measures), with one tie. These comparisons share images and metrics and are descriptive.

For Integrated Gradients, Engstrom obtained the strongest clean grounding across all
reported measures, including an attribution mass of 0.593 and a pointing-game hit rate of 0.776.
Salman R50, Salman WRN, and Chen WRN produced similar attribution
mass and pointing-game hit rates.

For Grad-CAM, the results depended on the selected metric. Wong achieved the highest
attribution mass inside the mask, whereas Salman R50 achieved the highest IoU values.
Standard R50 also obtained relatively competitive clean Grad-CAM IoU scores despite being
non-robust.

The Occlusion results showed a similarly mixed pattern. Standard R50 achieved the highest clean
pointing-game hit rate, while Engstrom obtained the highest attribution mass and IoU
scores. Clean spatial grounding therefore varied across models, attribution methods, and metrics.

\begin{table}[tbp]
\centering
\caption{Attribution--mask alignment on clean images. Entries are mean $\pm$ sample SD across images; higher means indicate stronger alignment. Bold values mark maxima within each method using the source precision.}
\label{tab:results-2}
\scriptsize
\setlength{\tabcolsep}{5pt}
\begin{tabular}{@{}lccccc@{}}
\toprule
\textbf{Model} & \textbf{Mass} & \textbf{Pointing} & \textbf{IoU@10} & \textbf{IoU@20} & \textbf{IoU@30} \\
\midrule
\multicolumn{6}{@{}l}{\emph{Integrated Gradients}} \\
Standard R50 & 0.495$\pm$0.277 & 0.624$\pm$0.484 & 0.141$\pm$0.093 & 0.215$\pm$0.117 & 0.265$\pm$0.136 \\
Wong & 0.528$\pm$0.268 & 0.702$\pm$0.457 & 0.123$\pm$0.060 & 0.198$\pm$0.080 & 0.254$\pm$0.103 \\
Engstrom & \textbf{0.593$\pm$0.261} & \textbf{0.776$\pm$0.417} & \textbf{0.162$\pm$0.088} & \textbf{0.243$\pm$0.111} & \textbf{0.295$\pm$0.130} \\
Salman R50 & 0.585$\pm$0.259 & 0.766$\pm$0.423 & 0.135$\pm$0.060 & 0.195$\pm$0.077 & 0.233$\pm$0.097 \\
Salman WRN & 0.590$\pm$0.257 & 0.770$\pm$0.421 & 0.153$\pm$0.078 & 0.230$\pm$0.100 & 0.280$\pm$0.120 \\
Chen WRN & 0.590$\pm$0.257 & 0.772$\pm$0.420 & 0.151$\pm$0.078 & 0.226$\pm$0.100 & 0.275$\pm$0.120 \\
\midrule
\multicolumn{6}{@{}l}{\emph{Grad-CAM}} \\
Standard R50 & 0.531$\pm$0.265 & 0.682$\pm$0.466 & 0.195$\pm$0.118 & 0.295$\pm$0.136 & 0.354$\pm$0.147 \\
Wong & \textbf{0.641$\pm$0.300} & 0.745$\pm$0.436 & 0.199$\pm$0.124 & 0.302$\pm$0.148 & 0.361$\pm$0.161 \\
Engstrom & 0.584$\pm$0.275 & 0.752$\pm$0.432 & 0.204$\pm$0.123 & 0.306$\pm$0.144 & 0.367$\pm$0.157 \\
Salman R50 & 0.577$\pm$0.275 & \textbf{0.755$\pm$0.430} & \textbf{0.210$\pm$0.127} & \textbf{0.314$\pm$0.147} & \textbf{0.375$\pm$0.160} \\
Salman WRN & 0.595$\pm$0.279 & 0.745$\pm$0.436 & 0.209$\pm$0.125 & 0.311$\pm$0.143 & 0.371$\pm$0.157 \\
Chen WRN & 0.617$\pm$0.299 & 0.722$\pm$0.448 & 0.197$\pm$0.121 & 0.295$\pm$0.139 & 0.349$\pm$0.150 \\
\midrule
\multicolumn{6}{@{}l}{\emph{Occlusion}} \\
Standard R50 & 0.526$\pm$0.282 & \textbf{0.719$\pm$0.450} & 0.174$\pm$0.114 & 0.237$\pm$0.124 & 0.273$\pm$0.138 \\
Wong & 0.510$\pm$0.308 & 0.630$\pm$0.483 & 0.163$\pm$0.123 & 0.246$\pm$0.154 & 0.295$\pm$0.170 \\
Engstrom & \textbf{0.532$\pm$0.297} & 0.691$\pm$0.462 & \textbf{0.181$\pm$0.125} & \textbf{0.264$\pm$0.149} & \textbf{0.311$\pm$0.166} \\
Salman R50 & 0.525$\pm$0.298 & 0.670$\pm$0.470 & 0.176$\pm$0.124 & 0.260$\pm$0.150 & 0.307$\pm$0.167 \\
Salman WRN & 0.529$\pm$0.296 & 0.692$\pm$0.462 & 0.179$\pm$0.124 & 0.260$\pm$0.146 & 0.306$\pm$0.163 \\
Chen WRN & 0.527$\pm$0.299 & 0.669$\pm$0.471 & 0.172$\pm$0.121 & 0.249$\pm$0.144 & 0.294$\pm$0.161 \\
\bottomrule
\end{tabular}
\end{table}

\subsection{Spatial Grounding Under Attack}
\label{sec:pgd-grounding-results}

Table~\ref{tab:results-3} presents mask-alignment results for explanations generated from
PGD-\(4/255\) images. Mean spatial-grounding scores generally changed less for the robust checkpoints than for
Standard R50, particularly for Grad-CAM and Occlusion. For Salman R50, Grad-CAM attribution
mass changed from 0.577 to 0.572 and pointing-game hit rate from 0.755 to 0.738; its Grad-CAM
IoU@30 decreased from 0.375 to 0.367.

Standard R50 showed larger reductions for these methods. Its Grad-CAM attribution mass
decreased from 0.531 to 0.446, and its pointing-game hit rate decreased from 0.682 to 0.544.
Its Occlusion attribution mass decreased from 0.526 to 0.437, while its pointing-game hit rate
decreased from 0.719 to 0.529. For Salman R50, Occlusion mass changed from 0.525 to 0.512
and pointing-game hit rate from 0.670 to 0.642.

Tables~\ref{tab:ground-2} and~\ref{tab:ground-8} in Appendix~\ref{app:budgets} report the same measures at PGD-\(2/255\) and
PGD-\(8/255\). At the displayed precision, robust checkpoints exceeded Standard R50 in 69 of 75 comparisons at
each of the three budgets. All exceptions were IG IoU scores of Wong and Salman R50. The Grad-CAM attribution
mass of Standard R50 decreased from 0.531 on clean images to 0.491, 0.446 and 0.409 as the budget increased,
whereas the robust checkpoints still ranged from 0.562 to 0.610 at PGD-\(8/255\). For Occlusion, most of the
decrease of Standard R50 occurred at the smallest budget: its pointing-game hit rate was 0.719 on clean images and
0.550, 0.529 and 0.516 at the three budgets.

Integrated Gradients showed comparatively small changes in aggregate mask-alignment means for both
standard and robust models. Similar dataset-level alignment scores do not necessarily indicate that
individual clean and adversarial explanations remained unchanged. This distinction is examined
directly through the explanation-similarity measures in Section~\ref{sec:stability-results}.

\begin{table}[tbp]
\centering
\caption{Attribution--mask alignment under PGD-\(4/255\). Entries are mean $\pm$ sample SD across images. Bold values are marked as in Table~\ref{tab:results-2}.}
\label{tab:results-3}
\scriptsize
\setlength{\tabcolsep}{5pt}
\begin{tabular}{@{}lccccc@{}}
\toprule
\textbf{Model} & \textbf{Mass} & \textbf{Pointing} & \textbf{IoU@10} & \textbf{IoU@20} & \textbf{IoU@30} \\
\midrule
\multicolumn{6}{@{}l}{\emph{Integrated Gradients}} \\
Standard R50 & 0.481$\pm$0.280 & 0.622$\pm$0.485 & 0.132$\pm$0.089 & 0.204$\pm$0.115 & 0.253$\pm$0.136 \\
Wong & 0.518$\pm$0.271 & 0.672$\pm$0.469 & 0.120$\pm$0.059 & 0.195$\pm$0.080 & 0.251$\pm$0.103 \\
Engstrom & \textbf{0.584$\pm$0.265} & \textbf{0.766$\pm$0.423} & \textbf{0.158$\pm$0.086} & \textbf{0.239$\pm$0.110} & \textbf{0.291$\pm$0.131} \\
Salman R50 & 0.577$\pm$0.263 & 0.755$\pm$0.430 & 0.132$\pm$0.060 & 0.193$\pm$0.077 & 0.232$\pm$0.097 \\
Salman WRN & 0.583$\pm$0.261 & 0.752$\pm$0.432 & 0.150$\pm$0.078 & 0.227$\pm$0.100 & 0.277$\pm$0.120 \\
Chen WRN & 0.584$\pm$0.261 & 0.763$\pm$0.425 & 0.149$\pm$0.077 & 0.224$\pm$0.100 & 0.274$\pm$0.120 \\
\midrule
\multicolumn{6}{@{}l}{\emph{Grad-CAM}} \\
Standard R50 & 0.446$\pm$0.325 & 0.544$\pm$0.498 & 0.140$\pm$0.112 & 0.224$\pm$0.143 & 0.282$\pm$0.160 \\
Wong & \textbf{0.628$\pm$0.308} & 0.722$\pm$0.448 & 0.191$\pm$0.122 & 0.291$\pm$0.148 & 0.349$\pm$0.161 \\
Engstrom & 0.576$\pm$0.279 & 0.724$\pm$0.447 & 0.196$\pm$0.120 & 0.297$\pm$0.143 & 0.356$\pm$0.157 \\
Salman R50 & 0.572$\pm$0.277 & \textbf{0.738$\pm$0.440} & \textbf{0.204$\pm$0.125} & \textbf{0.307$\pm$0.146} & \textbf{0.367$\pm$0.159} \\
Salman WRN & 0.588$\pm$0.283 & 0.725$\pm$0.446 & 0.201$\pm$0.122 & 0.301$\pm$0.143 & 0.361$\pm$0.157 \\
Chen WRN & 0.608$\pm$0.305 & 0.698$\pm$0.459 & 0.190$\pm$0.119 & 0.287$\pm$0.139 & 0.342$\pm$0.151 \\
\midrule
\multicolumn{6}{@{}l}{\emph{Occlusion}} \\
Standard R50 & 0.437$\pm$0.342 & 0.529$\pm$0.499 & 0.123$\pm$0.097 & 0.192$\pm$0.122 & 0.240$\pm$0.140 \\
Wong & 0.496$\pm$0.318 & 0.608$\pm$0.488 & 0.152$\pm$0.120 & 0.231$\pm$0.151 & 0.279$\pm$0.169 \\
Engstrom & 0.518$\pm$0.310 & \textbf{0.657$\pm$0.475} & \textbf{0.166$\pm$0.121} & \textbf{0.243$\pm$0.147} & \textbf{0.288$\pm$0.165} \\
Salman R50 & 0.512$\pm$0.309 & 0.642$\pm$0.479 & 0.163$\pm$0.121 & 0.242$\pm$0.148 & 0.287$\pm$0.165 \\
Salman WRN & 0.515$\pm$0.308 & 0.657$\pm$0.475 & 0.164$\pm$0.119 & 0.238$\pm$0.142 & 0.281$\pm$0.160 \\
Chen WRN & \textbf{0.520$\pm$0.310} & 0.647$\pm$0.478 & 0.161$\pm$0.118 & 0.234$\pm$0.142 & 0.278$\pm$0.159 \\
\bottomrule
\end{tabular}
\end{table}

\subsection{Explanation Stability Under Attack}
\label{sec:stability-results}

Table~\ref{tab:results-4} reports the similarity between the clean and attacked attribution
maps at each PGD budget. For every attribution method, similarity measure and budget, all five robust
checkpoints had higher mean stability scores than Standard R50. Mean stability decreased as the budget increased
for every model, method and measure. In 44 of 45 comparisons, the robust checkpoint was more stable at PGD-\(8/255\)
than Standard R50 at PGD-\(2/255\). The exception was the IG cosine similarity of Wong (0.727 versus 0.732).
This is a descriptive comparison of
the observed means; the reported sample standard deviations quantify variation across valid image
pairs and are not tests of statistical significance.

For Integrated Gradients at PGD-\(4/255\), Standard R50 obtained a cosine similarity of 0.681 and a top-10\% Jaccard
score of 0.232. In comparison, the robust models obtained cosine similarities between 0.826 and
0.951. Salman R50 achieved the highest Spearman correlation and Jaccard score at every budget. Chen WRN achieved the
highest cosine similarity at PGD-\(4/255\) and PGD-\(8/255\) and tied with Salman R50 at PGD-\(2/255\).

For Grad-CAM at PGD-\(4/255\), the smallest robust-to-standard difference in mean cosine similarity was 0.283. The robust models produced cosine similarities between
0.959 and 0.990, compared with 0.676 for Standard R50. At PGD-\(8/255\), the corresponding
range was 0.877 to 0.954, compared with 0.621. Salman R50 achieved the highest values
across all three Grad-CAM stability measures at every budget.

For Occlusion at PGD-\(4/255\), Standard R50 obtained a cosine similarity of 0.465 and a Spearman correlation of
0.259. The robust models achieved cosine similarities above 0.95 and Spearman correlations
above 0.90. Wong produced the highest Occlusion stability scores at PGD-\(4/255\) and PGD-\(8/255\), despite being
the least accurate robust classifier in every condition. At PGD-\(2/255\), Salman R50 and Chen WRN led these measures, by at most
0.002 over Wong.

\begin{table}[tbp]
\centering
\caption{Similarity between clean and attacked attribution maps at each PGD budget. Entries are mean $\pm$ sample SD across valid image pairs. Bold values mark maxima within each method and column at the displayed precision, including ties. Undefined values associated with constant attribution maps were omitted; Appendix~\ref{app:counts} reports the valid Spearman counts.}
\label{tab:results-4}
\scriptsize
\setlength{\tabcolsep}{2.4pt}
\begin{tabular}{@{}lccccccccc@{}}
\toprule
 & \multicolumn{3}{c}{\textbf{Cosine}} & \multicolumn{3}{c}{\textbf{Spearman}} & \multicolumn{3}{c}{\textbf{Jaccard@10}} \\
\cmidrule(lr){2-4}\cmidrule(lr){5-7}\cmidrule(l){8-10}
\textbf{Model} & \textbf{2/255} & \textbf{4/255} & \textbf{8/255} & \textbf{2/255} & \textbf{4/255} & \textbf{8/255} & \textbf{2/255} & \textbf{4/255} & \textbf{8/255} \\
\midrule
\multicolumn{10}{@{}l}{\emph{Integrated Gradients}} \\
Standard R50 & 0.732$\pm$0.071 & 0.681$\pm$0.062 & 0.640$\pm$0.054 & 0.603$\pm$0.142 & 0.539$\pm$0.149 & 0.485$\pm$0.154 & 0.285$\pm$0.092 & 0.232$\pm$0.082 & 0.193$\pm$0.075 \\
Wong & 0.896$\pm$0.080 & 0.826$\pm$0.106 & 0.727$\pm$0.120 & 0.840$\pm$0.106 & 0.769$\pm$0.119 & 0.688$\pm$0.119 & 0.676$\pm$0.114 & 0.560$\pm$0.109 & 0.438$\pm$0.090 \\
Engstrom & 0.977$\pm$0.015 & 0.939$\pm$0.036 & 0.850$\pm$0.072 & 0.947$\pm$0.030 & 0.901$\pm$0.047 & 0.822$\pm$0.077 & 0.774$\pm$0.047 & 0.659$\pm$0.065 & 0.517$\pm$0.078 \\
Salman R50 & \textbf{0.981$\pm$0.011} & 0.949$\pm$0.031 & 0.868$\pm$0.066 & \textbf{0.985$\pm$0.012} & \textbf{0.974$\pm$0.014} & \textbf{0.952$\pm$0.019} & \textbf{0.808$\pm$0.048} & \textbf{0.710$\pm$0.059} & \textbf{0.583$\pm$0.072} \\
Salman WRN & 0.977$\pm$0.013 & 0.942$\pm$0.032 & 0.858$\pm$0.067 & 0.932$\pm$0.043 & 0.886$\pm$0.053 & 0.812$\pm$0.070 & 0.775$\pm$0.051 & 0.663$\pm$0.061 & 0.526$\pm$0.069 \\
Chen WRN & \textbf{0.981$\pm$0.011} & \textbf{0.951$\pm$0.026} & \textbf{0.872$\pm$0.058} & 0.951$\pm$0.028 & 0.909$\pm$0.039 & 0.834$\pm$0.061 & 0.806$\pm$0.042 & 0.700$\pm$0.054 & 0.556$\pm$0.068 \\
\midrule
\multicolumn{10}{@{}l}{\emph{Grad-CAM}} \\
Standard R50 & 0.750$\pm$0.249 & 0.676$\pm$0.289 & 0.621$\pm$0.304 & 0.517$\pm$0.376 & 0.398$\pm$0.413 & 0.314$\pm$0.418 & 0.234$\pm$0.228 & 0.176$\pm$0.206 & 0.138$\pm$0.188 \\
Wong & 0.986$\pm$0.045 & 0.959$\pm$0.094 & 0.877$\pm$0.187 & 0.970$\pm$0.059 & 0.931$\pm$0.109 & 0.829$\pm$0.215 & 0.866$\pm$0.135 & 0.765$\pm$0.191 & 0.603$\pm$0.253 \\
Engstrom & 0.995$\pm$0.016 & 0.982$\pm$0.046 & 0.929$\pm$0.127 & 0.989$\pm$0.026 & 0.961$\pm$0.079 & 0.865$\pm$0.213 & 0.871$\pm$0.121 & 0.762$\pm$0.189 & 0.586$\pm$0.257 \\
Salman R50 & \textbf{0.998$\pm$0.007} & \textbf{0.990$\pm$0.030} & \textbf{0.954$\pm$0.093} & \textbf{0.994$\pm$0.016} & \textbf{0.976$\pm$0.056} & \textbf{0.903$\pm$0.168} & \textbf{0.896$\pm$0.097} & \textbf{0.803$\pm$0.160} & \textbf{0.634$\pm$0.238} \\
Salman WRN & 0.996$\pm$0.010 & 0.984$\pm$0.044 & 0.936$\pm$0.121 & 0.991$\pm$0.019 & 0.970$\pm$0.064 & 0.890$\pm$0.184 & 0.886$\pm$0.104 & 0.786$\pm$0.170 & 0.615$\pm$0.241 \\
Chen WRN & 0.991$\pm$0.035 & 0.967$\pm$0.080 & 0.880$\pm$0.193 & 0.979$\pm$0.047 & 0.947$\pm$0.098 & 0.832$\pm$0.258 & 0.884$\pm$0.123 & 0.784$\pm$0.186 & 0.597$\pm$0.265 \\
\midrule
\multicolumn{10}{@{}l}{\emph{Occlusion}} \\
Standard R50 & 0.522$\pm$0.267 & 0.465$\pm$0.269 & 0.423$\pm$0.263 & 0.346$\pm$0.246 & 0.259$\pm$0.247 & 0.189$\pm$0.245 & 0.208$\pm$0.185 & 0.168$\pm$0.165 & 0.140$\pm$0.149 \\
Wong & 0.989$\pm$0.038 & \textbf{0.966$\pm$0.076} & \textbf{0.906$\pm$0.145} & 0.968$\pm$0.064 & \textbf{0.926$\pm$0.107} & \textbf{0.824$\pm$0.182} & 0.853$\pm$0.134 & \textbf{0.753$\pm$0.190} & \textbf{0.595$\pm$0.242} \\
Engstrom & 0.987$\pm$0.038 & 0.955$\pm$0.090 & 0.875$\pm$0.169 & 0.962$\pm$0.062 & 0.902$\pm$0.121 & 0.774$\pm$0.205 & 0.837$\pm$0.137 & 0.719$\pm$0.200 & 0.542$\pm$0.249 \\
Salman R50 & \textbf{0.990$\pm$0.031} & 0.964$\pm$0.078 & 0.889$\pm$0.163 & \textbf{0.969$\pm$0.054} & 0.920$\pm$0.107 & 0.798$\pm$0.197 & 0.853$\pm$0.127 & 0.745$\pm$0.187 & 0.573$\pm$0.242 \\
Salman WRN & 0.987$\pm$0.036 & 0.955$\pm$0.088 & 0.868$\pm$0.175 & 0.962$\pm$0.060 & 0.901$\pm$0.117 & 0.763$\pm$0.207 & 0.837$\pm$0.133 & 0.720$\pm$0.194 & 0.541$\pm$0.246 \\
Chen WRN & \textbf{0.990$\pm$0.031} & 0.963$\pm$0.076 & 0.877$\pm$0.166 & 0.968$\pm$0.052 & 0.916$\pm$0.104 & 0.780$\pm$0.196 & \textbf{0.855$\pm$0.120} & 0.744$\pm$0.181 & 0.554$\pm$0.241 \\
\bottomrule
\end{tabular}
\end{table}

\subsection{Qualitative Attribution Examples}
\label{sec:qualitative-attribution-results}

\begin{figure}[tbp]
\centering
\includegraphics[width=\textwidth]{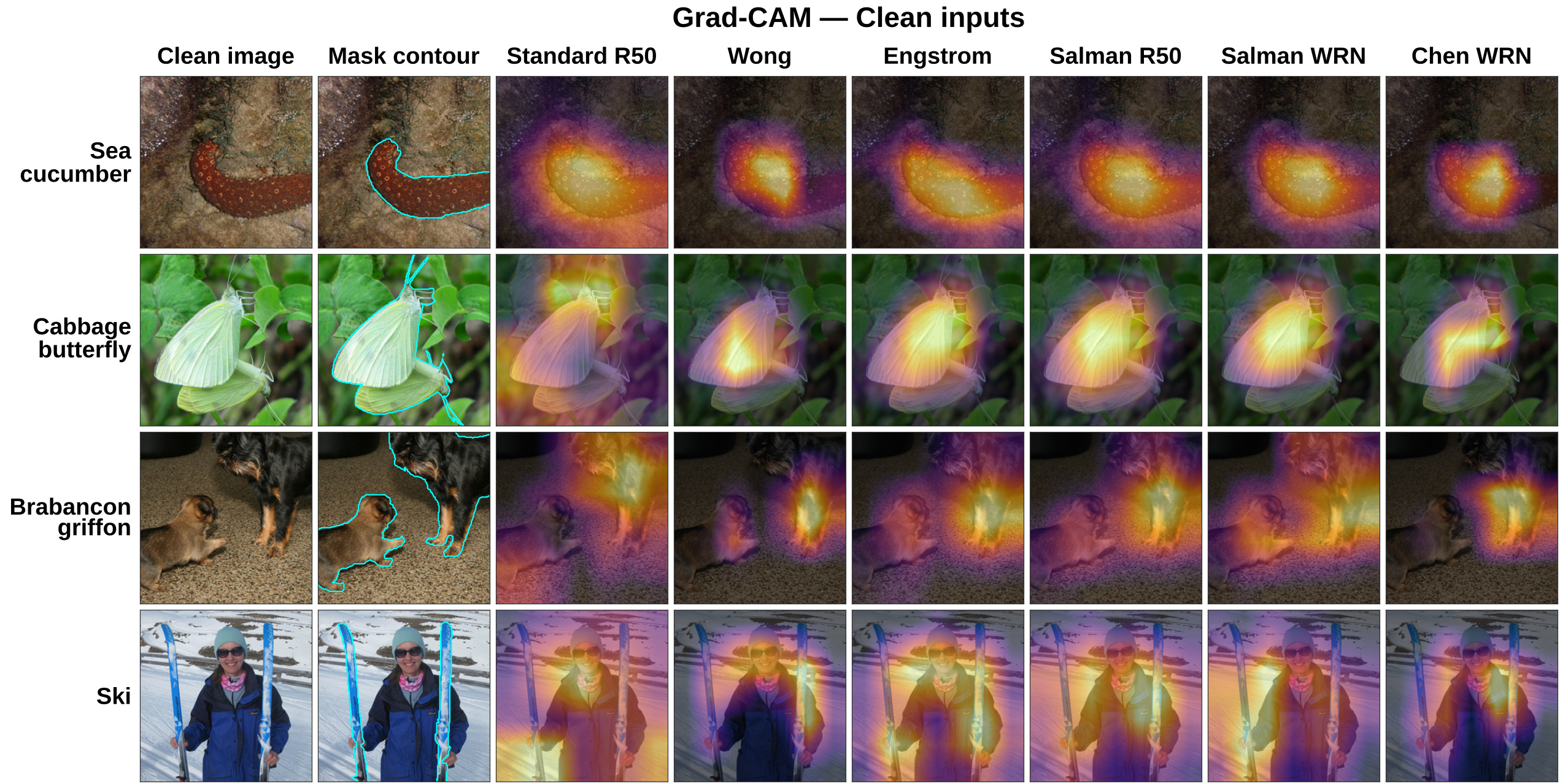}
\caption{Clean Grad-CAM maps. From left to right, the columns show the image, foreground contour, Standard R50, Wong, Engstrom, Salman R50, Salman WRN and Chen WRN. Rows show sea cucumber, cabbage butterfly, Brabancon griffon and ski. Each overlay has its own display scale.}
\label{fig:qual-gradcam-clean}
\end{figure}

\begin{figure}[tbp]
\centering
\includegraphics[width=\textwidth]{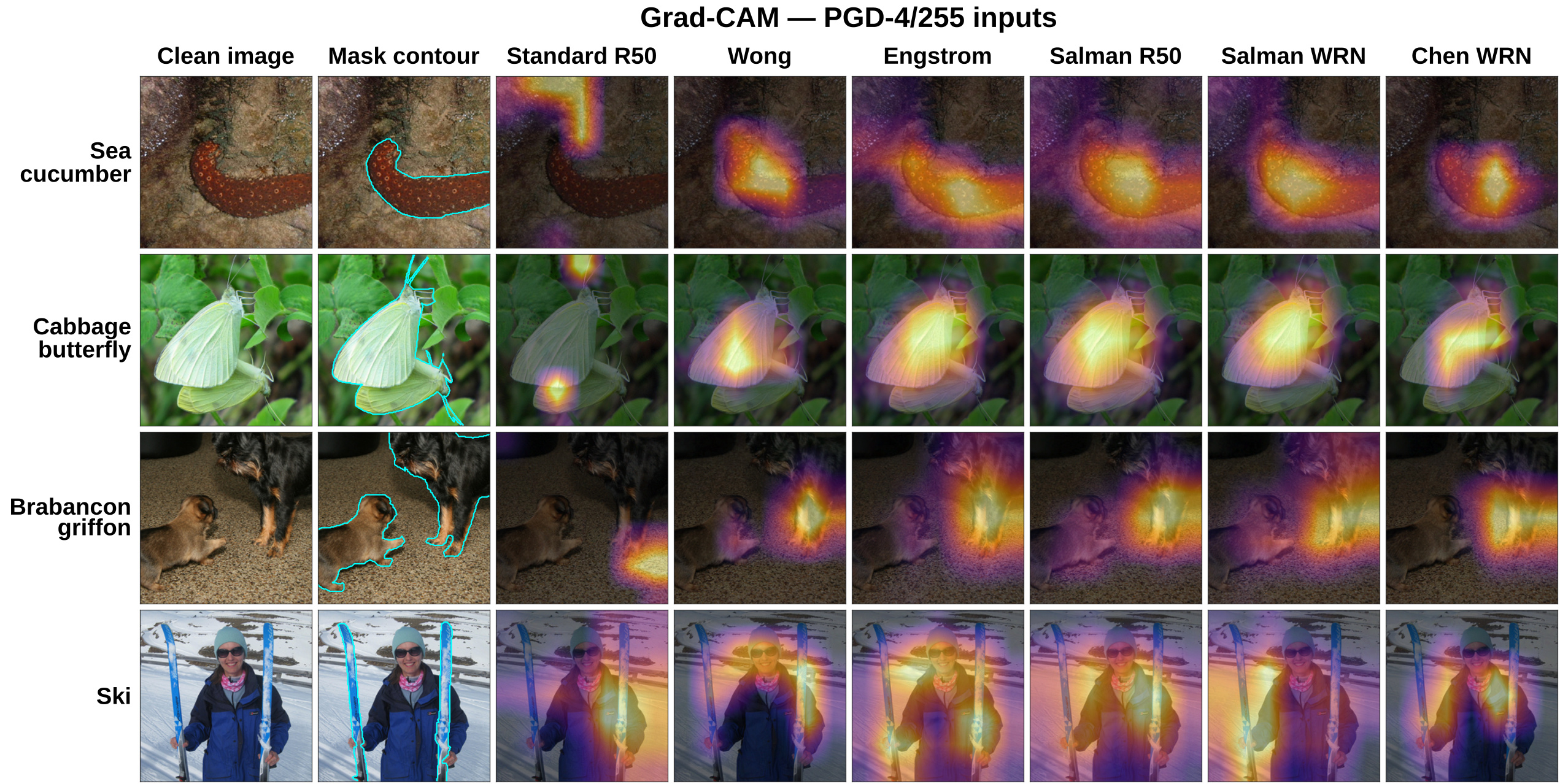}
\caption{Grad-CAM under PGD-$4/255$ in the order of Fig.~\ref{fig:qual-gradcam-clean}. The reference and contour remain clean. Each model column shows its own attacked input and attribution.}
\label{fig:qual-gradcam-pgd4}
\end{figure}

Figures~\ref{fig:qual-gradcam-clean} and~\ref{fig:qual-gradcam-pgd4} illustrate Grad-CAM, which consistently separated Standard R50 from the robust classifiers in both stability and foreground overlap under attack. Appendix~\ref{app:visual} presents the corresponding IG and Occlusion figures. The figures show all six classifiers: Standard R50,
Wong, Engstrom, Salman R50, Salman WRN, and Chen WRN. They illustrate different empirical profiles
and are not intended to establish a ranking or to replace the quantitative comparison in Tables~\ref{tab:results-1}--\ref{tab:results-4}.

The attribution panels use the same four validation examples, which were chosen for illustration:
sea cucumber, cabbage butterfly, Brabancon griffon, and ski. These examples illustrate selected
attribution patterns and are not intended to represent the full 300-category validation set. For
Standard R50, the Grad-CAM cosine similarity between the clean and PGD-\(4/255\) maps is 0.17, 0.37,
0.20 and 0.75 for these images, in this order, compared with a dataset mean of 0.676
(Table~\ref{tab:results-4}). Three of the four images therefore show a larger change than average for
this classifier. In each figure, the first two columns show the clean reference image
and its ground-truth segmentation contour. The remaining columns show the attribution maps for
the listed models. For the PGD condition, each map is computed from that model's own PGD-\(4/255\)
input; the attacked inputs are generated separately for each model and therefore need not be
pixel-identical across model columns. The clean reference and contour are retained to provide a
common spatial reference.

For display, each attribution map is independently normalized using its 99th percentile (or its maximum when the percentile is zero). Thus,
heatmap colors describe the relative spatial distribution within an individual map; they do not
represent absolute attribution magnitude and must not be compared quantitatively across models,
conditions, or attribution methods. Dataset-level comparisons are based on the metrics in
Tables~\ref{tab:results-2}--\ref{tab:results-4}.

Grad-CAM produces smoother, more spatially aggregated maps than IG. For the five robust models,
the main activation stays in nearly the same place under attack. For Standard R50, it moves
off the sea cucumber and the dogs, and it breaks into two small regions in the butterfly image. In the
ski image, most of the Grad-CAM attribution of all six classifiers lies outside the skis, on the person
and the snow, for both clean and attacked inputs. The clean and PGD panels make these changes visible for each
checkpoint, but the selected examples alone cannot establish the dataset-wide stability pattern
reported in Table~\ref{tab:results-4}.

\subsection{Relationship Between Predictive Robustness and Explanation Behavior}
\label{sec:robustness-and-explanation-results}

The results reveal the clearest distinction between standard and robust models in explanation
stability. Although Standard R50 achieved the highest clean classification accuracy and occasionally
competitive clean mask-alignment scores, its attribution maps were substantially less consistent
at every attack budget. In contrast, all robust models maintained considerably higher
clean-to-adversarial similarity across Integrated Gradients, Grad-CAM, and Occlusion.

Spatial grounding on clean images showed a less uniform relationship with predictive robustness.
Different robust models performed best depending on the attribution method and evaluation metric,
and Standard R50 remained competitive on some clean Grad-CAM and Occlusion measures. Moreover,
adversarial accuracy did not determine the ranking of explanation performance among the robust
models. Chen WRN achieved the highest classification accuracy and Salman R50 the strongest Grad-CAM stability
at every attack budget, whereas Wong achieved the highest mean Occlusion stability at PGD-\(4/255\) and
PGD-\(8/255\). Overall, the findings indicate that adversarial robustness is most
consistently associated with greater explanation stability, while spatial grounding remains
dependent on the model, attribution method, and evaluation measure.

\section{Discussion}\label{sec:discussion}

\subsection{Principal Findings}

The principal finding of this study is that adversarial robustness was consistently associated with more stable explanations and, under attack, with better-preserved spatial grounding. Across all 135 comparisons, every robust model exceeded Standard R50 on cosine similarity, Spearman correlation, and top-10\% Jaccard similarity for all three attribution methods and all three attack budgets. At each budget, robust models had higher means in 69 of 75 grounding comparisons at the displayed precision, with one tie at PGD-4/255 and one at PGD-8/255. Every robust model exceeded Standard R50 on all Grad-CAM and Occlusion grounding metrics and on IG attribution mass and pointing-game hit rate at every budget. On clean images, the grounding advantage of the robust models was smaller and less consistent across attribution methods and metrics.

These results also show that explanation stability and spatial grounding are distinct properties. Stability describes whether an attribution map remains similar under a specified perturbation. Spatial grounding describes whether its highlighted regions overlap an externally defined foreground mask. A stable explanation can consistently emphasize regions outside that mask, while an explanation with substantial foreground overlap can change its pixel-level attribution structure under attack. Chen et al. \cite{r30} make a related observation for adversarially trained models, noting that attributions can remain stable under attack while relying on spurious features. Neither property alone establishes that the highlighted regions causally determine the model output.

Standard R50 combined the highest clean classification performance with the lowest explanation stability, yet remained competitive on selected clean-image grounding metrics and achieved the highest clean Occlusion pointing-game hit rate. Among the robust models, those with the highest adversarial classification performance did not consistently achieve the highest grounding or stability scores. Robustness was therefore associated with a clear advantage over the standard baseline, but the rankings of robust models depended on the explanation metric.

\subsection{Predictive Robustness and Explanation Stability}

The consistent stability advantage of the robust models is the strongest descriptive pattern in the evaluation. It appears across gradient-based, activation-based, and perturbation-based explanations, and across measures of attribution magnitude similarity, rank agreement, and overlap between highly attributed pixel sets. This agreement across methods, metrics and attack budgets indicates that the pattern is not restricted to one particular similarity measure or perturbation size. It is also consistent with prior work: Tan and Tian \cite{r27} related local explanation sensitivity to model regularity under method-specific assumptions, and Bhusal et al. \cite{r31} reported more input-stable saliency maps after adversarial training. The low stability of Standard R50 under attacks on the classification loss complements the explanation fragility that Ghorbani et al. \cite{r15} reported for attacks designed to alter explanations.

Within the robust group, the ordering of explanation stability differs from that of adversarial accuracy. Chen WRN achieved the highest adversarial classification performance at every tested budget, but did not achieve the highest explanation stability across all methods. Salman R50 obtained the highest Grad-CAM stability scores and the highest IG Spearman and Jaccard similarities at every budget, whereas Wong obtained the highest Occlusion stability scores at PGD-4/255 and PGD-8/255. Higher adversarial classification performance therefore does not imply a corresponding increase in every explanation-stability measure.

Several mechanisms could contribute to the stability advantage. Smoother local decision functions may align input gradients more closely with the normals of nearby decision boundaries \cite{r9}, and robust training changes the learned feature representations \cite{r2,r7}, which may reduce the sensitivity of intermediate activations to bounded perturbations. However, the present study did not measure decision-boundary geometry, local smoothness, or feature semantics, nor did it manipulate these properties independently. These mechanisms therefore remain possible interpretations rather than explanations established by the experiments.

The stability results also have a specific scope. Explanations target the same ground-truth category before and after attack, regardless of the predicted label. Thus, the reported similarities describe the consistency of attribution to a fixed class score. They do not establish that the predicted class remains unchanged or that explanations of the model's selected prediction remain stable when that prediction changes.

\subsection{Spatial Grounding Under Attack and on Clean Images}

Under PGD-4/255, the robust models largely preserved their spatial grounding, whereas Standard R50 did not. The Grad-CAM attribution mass of Standard R50 decreased from 0.531 to 0.446 and its Grad-CAM pointing-game hit rate from 0.682 to 0.544, while its Occlusion pointing-game hit rate decreased from 0.719 to 0.529. In contrast, the Grad-CAM attribution mass of the robust models remained between 0.572 and 0.628 under attack, close to their clean values. This difference widened with the budget: at PGD-8/255, the Grad-CAM attribution mass was 0.409 for Standard R50 and between 0.562 and 0.610 for the robust models. At PGD-4/255, Standard R50 classified only two attacked images correctly, so at most two images could have been classified correctly both before and after the attack. For Chen WRN that intersection contains at least 1,988 images (Appendix~\ref{app:counts}). These different outcome distributions limit interpretation of the aggregate comparison. Accuracy alone cannot determine how often an incorrect prediction changed to another incorrect label.

On clean images, spatial grounding showed greater heterogeneity. The robust models did not uniformly outperform Standard R50 across all overlap measures, and IG produced mixed IoU results on both clean and attacked inputs. These results partly agree with Nourelahi et al. \cite{r32}, who found that robust CNNs obtained higher explainability scores for gradient-based, but not for CAM-based or perturbation-based, attribution methods. In the present evaluation, the robust models exceeded Standard R50 in clean IG attribution mass and pointing-game hit rate, whereas Standard R50 achieved the highest clean Occlusion pointing-game hit rate. Unlike their findings, the robust models here also exceeded Standard R50 in clean Grad-CAM attribution mass and pointing-game hit rate, although the two studies use different evaluation metrics. This variation cautions against treating adversarial robustness as a general guarantee of improved foreground alignment on clean inputs.

The grounding metrics also capture different aspects of a map. Attribution mass measures the proportion of total nonnegative attribution assigned to the foreground. The pointing game evaluates only the maximum-attribution location. Top-fraction IoU evaluates the spatial overlap of a fixed-size set of highly attributed pixels with the foreground region. A map can therefore obtain a favorable value on one measure without performing equally well on the others. Consistent with this distinction, the highest-scoring model often differed across grounding metrics for the same attribution method, which supports reporting multiple complementary grounding measures rather than selecting a single score as a comprehensive measure of spatial explanation quality.

Interpretation must also account for the reference mask. The evaluation uses class-agnostic foreground, including all decoded foreground labels rather than only pixels belonging to the explanation target. Consequently, foreground overlap does not necessarily imply localization of the target category. Conversely, attribution outside the mask may reflect contextual information used by the classifier rather than an intrinsically invalid explanation. Grounding scores also depend on object size, because a spatially uniform map assigns attribution to the foreground in proportion to its area; comparisons are therefore most informative between models evaluated on the same images, as in this study. The present metrics quantify agreement with the specified foreground annotation; they do not determine whether all foreground attribution is relevant or all nonforeground attribution is inappropriate.

\subsection{Attribution Construction, Architecture, and Numerical Protocol}

Differences among explanation methods may contribute to their distinct grounding and stability profiles. Grad-CAM summarizes information from a convolutional representation and interpolates the resulting map to input resolution. IG aggregates attribution along a baseline-to-input path, whereas Occlusion measures responses to local input replacement. These procedures differ in spatial resolution, baseline dependence, and the manner in which local evidence is aggregated.

Such differences offer possible interpretations of the method-specific results, but their contributions were not isolated experimentally. For example, spatial aggregation could contribute to high Grad-CAM similarity, while Occlusion behavior could depend on its window size and stride. The study did not vary these settings, compare alternative target layers, or evaluate multiple baselines. It therefore cannot determine how much of the observed behavior is attributable to these choices.

The map-processing conventions further define what is being compared. IG uses absolute channel-wise attributions, while Occlusion retains nonnegative contributions before channel aggregation. The resulting scores concern these nonnegative spatial representations rather than signed evidence for and against a class. Likewise, quantitative metrics are calculated without the percentile scaling used for visualization. Visually similar panels and numerically similar attribution maps should therefore not be treated as interchangeable evidence.

Architecture and training procedure are additional sources of variation. The evaluated checkpoints include ResNet-50 and Wide ResNet-50-2 models trained using different recipes. Although the wider robust models achieved strong adversarial classification performance, they did not dominate explanation metrics. This observation does not isolate an effect of model width: architecture, training objective, optimization, and checkpoint-specific characteristics vary together.

Numerical storage is also part of the evaluated protocol. Adversarial perturbations are reconstructed from float16 caches, and stability compares clean maps retrieved from float16 storage with newly computed float32 adversarial maps. These choices may influence numerical comparisons, but their effects were not quantified. The results should therefore be interpreted as measurements of the implemented pipeline, without assuming that caching either explains or has no effect on the observed differences.

\subsection{Implications for Model and Explanation Evaluation}

The findings support evaluating predictive performance, spatial grounding, and explanation stability as complementary criteria. Robust training was associated with more stable explanations and with grounding that is better preserved under attack, but adversarial accuracy alone did not identify the robust model with the highest explanation scores, and clean accuracy did not identify the model with the most stable explanations. Similarly, foreground overlap alone did not characterize clean-to-adversarial consistency.

For applications requiring explanations that remain consistent under bounded input perturbations, the robust checkpoints showed a clear descriptive advantage over the standard baseline within the tested setting. However, stability should be accompanied by an assessment of what the explanation consistently highlights. Where target-object localization is important, class-specific annotations and task-appropriate localization criteria would provide evidence beyond the class-agnostic grounding measures used here.

For example, selecting Chen WRN for its classification accuracy would overlook the higher mean Grad-CAM stability of Salman R50. The intended explanation method and the property of interest should guide model selection.

These implications remain bounded by the evaluation design. The study does not establish human usefulness, causal faithfulness, or reliability in deployment. Those properties require additional assessments directed at the corresponding application and user requirements.

\subsection{Limitations}

First, the six pretrained classifiers differ in architecture
and training history, and the comparison includes only one
standard baseline. We therefore cannot isolate the effect of
adversarial training on explanation quality. The findings
may also depend on the adapted 300-class ImageNet-S task
and the specific checkpoints evaluated.

Second, we evaluated explanations under one type of attack, PGD
with ten steps and one random start, using fixed ground-truth
targets and class-agnostic foreground masks. These masks measure foreground
overlap even when the highlighted object belongs to another
class. Because we included all images regardless of prediction
correctness or attack success, differences in prediction
outcomes may partly explain the observed differences in
grounding and stability.

\subsection{Directions for Further Investigation}

A controlled comparison using matched architectures, training data, optimization settings, and repeated seeds would help distinguish the contributions of robustness and other model characteristics. Direct measurements of local smoothness, intermediate-feature sensitivity, and representation structure would be needed to assess the candidate mechanisms discussed above.

Further evaluation could also distinguish class-specific localization from general foreground agreement and separate fixed-ground-truth explanations from predicted-class explanations. Analyses stratified by correctness and attack success would clarify whether the observed stability and grounding patterns persist across different prediction outcomes.

Sensitivity analyses involving attribution baselines, target layers, Occlusion settings, and cache precision would help determine how strongly the findings depend on implementation choices. Comparing models on jointly valid pairs would improve the interpretation of undefined cases. Finally, intervention-based faithfulness measures \cite{r17,r18,r19} and application-specific human evaluations would extend the assessment beyond spatial overlap and stability, while preserving the distinction between these complementary properties.

\section{Conclusion}\label{sec:conclusion}

Across six pretrained classifiers evaluated on ImageNet-S300, each robust checkpoint showed higher mean similarity between clean and attacked maps than Standard R50 for every combination of attribution method, stability metric and attack budget. Foreground alignment differed less consistently on clean images. At every attack budget, all robust checkpoints exceeded Standard R50 on every Grad-CAM and Occlusion grounding measure, while the IG overlap results varied across checkpoints.

Chen WRN achieved the highest accuracy and Salman R50 led all three Grad-CAM stability measures at every attack budget, whereas Wong led all three Occlusion stability measures at PGD-4/255 and PGD-8/255. These rankings show why predictive robustness, foreground alignment and explanation stability merit separate evaluation. The observations concern fixed ground-truth targets and class-agnostic masks. They establish neither causal faithfulness nor a causal effect of adversarial training. Controlled training comparisons and paired analyses stratified by prediction outcome would help distinguish these effects.

\section*{Data and Code Availability}

The experimental code and aggregated results are available
at \url{https://github.com/Mohsen-gdr/-imagenets300-attribution}.
The ImageNet-S300 dataset and its segmentation annotations
are accessible through the official repository at
\url{https://github.com/LUSSeg/ImageNet-S}.
The original ImageNet images are subject to the applicable
access conditions of ImageNet.

\section*{Acknowledgment}

The authors thank the developers and maintainers of
RobustBench, Captum, and ImageNet-S for making their
resources publicly available and facilitating this research.

The authors also used OpenAI's ChatGPT to assist with manuscript revision, language
and grammar, \LaTeX{} formatting, and supplementary analysis code.
The authors take full responsibility for the content
of the manuscript.

\appendix
\section{Classification metrics and uncertainty}\label{app:class}
Table~\ref{tab:unc} reports the full classification results.
For each accuracy reported as a proportion rounded to four
decimal places, we recovered the unique integer count of
correct predictions among $n=4097$ images. We used the Wilson
score method~\cite{wilson} to calculate the pointwise 95\%
confidence intervals in the CI column. These intervals assume
independent observations from a common image population and
are approximate for a validation set with a fixed class mix.
They exclude variation across training runs and attack seeds.

\begin{table}[tbp]
\centering\small
\caption{Classification on 4,097 images. Acc. and balanced accuracy (BA) are percentages. CI denotes a pointwise 95\% confidence interval for accuracy.}
\label{tab:unc}
\begin{tabular}{@{}llrrrrrr@{}}
\toprule Model & Condition & Correct & Acc. & CI (\%) & BA & Macro $F_1$ & MCC\\ \midrule
Standard R50 & Clean & 3690 & 90.07 & [89.11, 90.94] & 90.04 & 0.8970 & 0.9003 \\
 & PGD-2/255 & 6 & 0.15 & [0.07, 0.32] & 0.15 & 0.0017 & $-$0.0018 \\
 & PGD-4/255 & 2 & 0.05 & [0.01, 0.18] & 0.05 & 0.0005 & $-$0.0028 \\
 & PGD-8/255 & 1 & 0.02 & [0.00, 0.14] & 0.03 & 0.0004 & $-$0.0031 \\\midrule
Wong & Clean & 2938 & 71.71 & [70.31, 73.07] & 71.47 & 0.7027 & 0.7162 \\
 & PGD-2/255 & 2443 & 59.63 & [58.12, 61.12] & 59.08 & 0.5758 & 0.5950 \\
 & PGD-4/255 & 1880 & 45.89 & [44.37, 47.42] & 45.12 & 0.4336 & 0.4571 \\
 & PGD-8/255 & 938 & 22.89 & [21.63, 24.21] & 22.30 & 0.2162 & 0.2264 \\\midrule
Engstrom & Clean & 3264 & 79.67 & [78.41, 80.87] & 79.43 & 0.7857 & 0.7960 \\
 & PGD-2/255 & 2737 & 66.80 & [65.35, 68.23] & 66.35 & 0.6510 & 0.6670 \\
 & PGD-4/255 & 2148 & 52.43 & [50.90, 53.95] & 51.58 & 0.5016 & 0.5227 \\
 & PGD-8/255 & 1006 & 24.55 & [23.26, 25.90] & 23.89 & 0.2337 & 0.2430 \\\midrule
Salman R50 & Clean & 3296 & 80.45 & [79.21, 81.63] & 80.42 & 0.7967 & 0.8039 \\
 & PGD-2/255 & 2877 & 70.22 & [68.80, 71.60] & 69.94 & 0.6896 & 0.7013 \\
 & PGD-4/255 & 2384 & 58.19 & [56.67, 59.69] & 57.55 & 0.5627 & 0.5806 \\
 & PGD-8/255 & 1310 & 31.97 & [30.56, 33.42] & 31.33 & 0.3063 & 0.3175 \\\midrule
Salman WRN & Clean & 3435 & 83.84 & [82.68, 84.94] & 83.63 & 0.8304 & 0.8379 \\
 & PGD-2/255 & 3014 & 73.57 & [72.19, 74.89] & 73.26 & 0.7234 & 0.7348 \\
 & PGD-4/255 & 2503 & 61.09 & [59.59, 62.58] & 60.67 & 0.5952 & 0.6097 \\
 & PGD-8/255 & 1360 & 33.20 & [31.77, 34.65] & 32.49 & 0.3191 & 0.3298 \\\midrule
Chen WRN & Clean & 3433 & 83.79 & [82.63, 84.89] & 83.87 & 0.8325 & 0.8374 \\
 & PGD-2/255 & 3097 & 75.59 & [74.25, 76.88] & 75.46 & 0.7475 & 0.7552 \\
 & PGD-4/255 & 2652 & 64.73 & [63.25, 66.18] & 64.49 & 0.6359 & 0.6462 \\
 & PGD-8/255 & 1654 & 40.37 & [38.88, 41.88] & 39.78 & 0.3930 & 0.4018 \\\bottomrule
\end{tabular}
\end{table}

\section{Prediction outcomes and metric coverage}\label{app:counts}
For clean and attacked correct counts $c$ and $a$, the number $b$ correct in both conditions satisfies
$\max(0,c+a-n)\leq b\leq\min(c,a)$.
The remaining counts are $c-b$, $a-b$ and $n-c-a+b$. Table~\ref{tab:bound} gives the possible sizes of all four groups. The ranges are arithmetic constraints. The marginal accuracies do not identify individual transitions or within-group attribution means.
\begin{table}[tbp]
\centering\small
\caption{Feasible image counts by correctness on clean and PGD-$4/255$ inputs. The endpoints within a row depend on the same intersection count.}
\label{tab:bound}
\begin{tabular}{@{}lrrrr@{}}
\toprule Model & Both correct & Clean only correct & Attacked only correct & Both incorrect\\ \midrule
Standard R50 & 0--2 & 3688--3690 & 0--2 & 405--407 \\
Wong & 721--1880 & 1058--2217 & 0--1159 & 0--1159 \\
Engstrom & 1315--2148 & 1116--1949 & 0--833 & 0--833 \\
Salman R50 & 1583--2384 & 912--1713 & 0--801 & 0--801 \\
Salman WRN & 1841--2503 & 932--1594 & 0--662 & 0--662 \\
Chen WRN & 1988--2652 & 781--1445 & 0--664 & 0--664 \\
\bottomrule\end{tabular}
\end{table}

\subsection{Effective sample sizes}
Each combination of model, method and attack budget starts with 4,097 image pairs. Grounding assigns zero mass to a zero map and retains its pointing and overlap scores. Both top-10\% sets contain 5,018 pixels by construction, so their union is nonempty and Jaccard similarity is defined for all 4,097 pairs. Cosine and Spearman similarity are undefined for some pairs. For IG, all 4,097 pairs have a defined Spearman value for every model and budget. For Grad-CAM, the valid Spearman counts of Standard R50 are 3,956, 3,779 and 3,583 at PGD-2/255, PGD-4/255 and PGD-8/255, and those of the robust models are between 3,975 and 4,097. For Occlusion, they are 3,745, 3,770 and 3,794 for Standard R50 and between 4,041 and 4,095 for the robust models. At the three budgets, 3.4\%, 7.8\% and 12.5\% of the attacked Grad-CAM maps and 8.6\%, 8.0\% and 7.4\% of the attacked Occlusion maps of Standard R50 are zero everywhere, compared with at most 2.4\% and 1.4\% for the robust models. Because a zero map counts as zero mass, these maps contribute to the lower attacked attribution mass of Standard R50. A common effective sample size for cosine and Spearman similarity cannot be assumed. Estimating paired bootstrap intervals for differences in means requires matching the per-image observations across checkpoints.

\subsection{Paired uncertainty for bounded scores}
We conducted a post hoc sensitivity analysis for the 150 grounding contrasts on clean and PGD-4/255 inputs and the 15 Jaccard contrasts at PGD-4/255, which have complete coverage. It does not include the other two budgets. For each image, the robust score minus the corresponding Standard R50 score is in $[-1,1]$. Its sample mean equals the difference of the two means because all images contribute to both. This identity does not require the two classifiers to be independent.

Assuming independent image pairs across the validation set, Hoeffding's inequality \cite{hoeffding} and a union bound give simultaneous confidence intervals with at least 95\% coverage for the 165 expected differences. With $m=165$ and $n=4097$, the half-width including rounding is
\[
 h=\sqrt{2\log(2m/0.05)/n}+0.0001\approx0.06562.
\]
We center each interval on the difference of the four-decimal means. The extra 0.0001 covers rounding of both means. The bound allows dependence among metrics. Its coverage depends on the independent-image assumption, which may fail for correlated images. It does not measure uncertainty across training runs.

All 15 Jaccard intervals lie above zero. The smallest mean difference was 0.3285 for Wong with IG. For grounding, 35 of 75 attacked intervals and 13 of 75 clean intervals lie above zero. One clean interval lies below zero (Wong, Occlusion pointing), and the rest include zero. These conservative intervals leave many small grounding differences unresolved. The ancillary file \nolinkurl{paired_intervals.csv} lists all 165 contrasts. Because cosine and Spearman similarity are undefined for some pairs, this calculation does not cover those measures.

\subsection{Sensitivity to ties}
For a top set of size $k$, suppose $h$ pixels exceed the cutoff and $t$ equal it, including $u$ foreground pixels. The selected $r=k-h$ tied pixels can contribute between $\max(0,r-t+u)$ and $\min(r,u)$ hits. If $v$ foreground pixels strictly exceed the cutoff, substituting either endpoint for $s$ in
\[
  \mathrm{IoU}=\frac{v+s}{k+|F|-v-s}
\]
gives the attainable overlap limits for that image. For example, the top 10\% of a $224\times224$ Occlusion map spans 19 full $16\times16$ cells and 154 further pixels if cell scores are distinct. Even in this case, selection within the last cell can affect overlap. With a constant map, identical index selection in both conditions gives Jaccard similarity one despite the absence of spatial preference. Quantifying this effect in the reported means requires the original maps.

\section{Spatial grounding at PGD-2/255 and PGD-8/255}\label{app:budgets}
Tables~\ref{tab:ground-2} and~\ref{tab:ground-8} report the grounding measures of Table~\ref{tab:results-3} at the other two attack budgets. The images, foreground masks and explanation targets are the same.

\begin{table}[tbp]
\centering
\caption{Attribution--mask alignment under PGD-\(2/255\). Entries are mean $\pm$ sample SD across images. Bold values mark maxima within each method at the displayed precision, including ties.}
\label{tab:ground-2}
\scriptsize
\setlength{\tabcolsep}{5pt}
\begin{tabular}{@{}lccccc@{}}
\toprule
\textbf{Model} & \textbf{Mass} & \textbf{Pointing} & \textbf{IoU@10} & \textbf{IoU@20} & \textbf{IoU@30} \\
\midrule
\multicolumn{6}{@{}l}{\emph{Integrated Gradients}} \\
Standard R50 & 0.485$\pm$0.280 & 0.618$\pm$0.486 & 0.135$\pm$0.091 & 0.208$\pm$0.117 & 0.257$\pm$0.137 \\
Wong & 0.522$\pm$0.269 & 0.681$\pm$0.466 & 0.122$\pm$0.059 & 0.197$\pm$0.080 & 0.252$\pm$0.103 \\
Engstrom & \textbf{0.589$\pm$0.263} & \textbf{0.772$\pm$0.419} & \textbf{0.160$\pm$0.087} & \textbf{0.241$\pm$0.110} & \textbf{0.293$\pm$0.131} \\
Salman R50 & 0.581$\pm$0.261 & 0.759$\pm$0.428 & 0.134$\pm$0.060 & 0.194$\pm$0.077 & 0.232$\pm$0.097 \\
Salman WRN & 0.587$\pm$0.259 & 0.765$\pm$0.424 & 0.152$\pm$0.078 & 0.228$\pm$0.100 & 0.279$\pm$0.120 \\
Chen WRN & 0.587$\pm$0.259 & 0.766$\pm$0.424 & 0.150$\pm$0.078 & 0.225$\pm$0.100 & 0.274$\pm$0.120 \\
\midrule
\multicolumn{6}{@{}l}{\emph{Grad-CAM}} \\
Standard R50 & 0.491$\pm$0.308 & 0.598$\pm$0.490 & 0.155$\pm$0.114 & 0.245$\pm$0.143 & 0.303$\pm$0.159 \\
Wong & \textbf{0.636$\pm$0.304} & 0.732$\pm$0.443 & 0.195$\pm$0.123 & 0.297$\pm$0.148 & 0.355$\pm$0.161 \\
Engstrom & 0.581$\pm$0.277 & 0.740$\pm$0.439 & 0.200$\pm$0.122 & 0.302$\pm$0.143 & 0.362$\pm$0.157 \\
Salman R50 & 0.575$\pm$0.276 & \textbf{0.745$\pm$0.436} & \textbf{0.207$\pm$0.126} & \textbf{0.311$\pm$0.146} & \textbf{0.372$\pm$0.159} \\
Salman WRN & 0.592$\pm$0.280 & 0.739$\pm$0.439 & 0.205$\pm$0.123 & 0.307$\pm$0.143 & 0.366$\pm$0.157 \\
Chen WRN & 0.614$\pm$0.301 & 0.710$\pm$0.454 & 0.195$\pm$0.121 & 0.292$\pm$0.139 & 0.347$\pm$0.150 \\
\midrule
\multicolumn{6}{@{}l}{\emph{Occlusion}} \\
Standard R50 & 0.449$\pm$0.347 & 0.550$\pm$0.498 & 0.124$\pm$0.099 & 0.190$\pm$0.121 & 0.237$\pm$0.139 \\
Wong & 0.504$\pm$0.313 & 0.619$\pm$0.486 & 0.158$\pm$0.122 & 0.239$\pm$0.153 & 0.287$\pm$0.170 \\
Engstrom & \textbf{0.527$\pm$0.304} & \textbf{0.675$\pm$0.468} & \textbf{0.174$\pm$0.123} & \textbf{0.254$\pm$0.149} & \textbf{0.300$\pm$0.166} \\
Salman R50 & 0.520$\pm$0.303 & 0.656$\pm$0.475 & 0.170$\pm$0.122 & 0.251$\pm$0.149 & 0.297$\pm$0.166 \\
Salman WRN & 0.524$\pm$0.302 & 0.674$\pm$0.469 & 0.172$\pm$0.121 & 0.249$\pm$0.144 & 0.293$\pm$0.162 \\
Chen WRN & 0.525$\pm$0.304 & 0.659$\pm$0.474 & 0.167$\pm$0.120 & 0.242$\pm$0.143 & 0.286$\pm$0.160 \\
\bottomrule
\end{tabular}
\end{table}

\begin{table}[tbp]
\centering
\caption{Attribution--mask alignment under PGD-\(8/255\). Entries are mean $\pm$ sample SD across images. Bold values mark maxima within each method at the displayed precision, including ties.}
\label{tab:ground-8}
\scriptsize
\setlength{\tabcolsep}{5pt}
\begin{tabular}{@{}lccccc@{}}
\toprule
\textbf{Model} & \textbf{Mass} & \textbf{Pointing} & \textbf{IoU@10} & \textbf{IoU@20} & \textbf{IoU@30} \\
\midrule
\multicolumn{6}{@{}l}{\emph{Integrated Gradients}} \\
Standard R50 & 0.476$\pm$0.281 & 0.620$\pm$0.485 & 0.130$\pm$0.086 & 0.200$\pm$0.113 & 0.250$\pm$0.134 \\
Wong & 0.511$\pm$0.274 & 0.661$\pm$0.474 & 0.118$\pm$0.058 & 0.193$\pm$0.081 & 0.249$\pm$0.104 \\
Engstrom & 0.573$\pm$0.270 & 0.745$\pm$0.436 & \textbf{0.153$\pm$0.084} & \textbf{0.234$\pm$0.109} & \textbf{0.286$\pm$0.130} \\
Salman R50 & 0.566$\pm$0.268 & 0.733$\pm$0.442 & 0.130$\pm$0.058 & 0.190$\pm$0.076 & 0.230$\pm$0.097 \\
Salman WRN & 0.573$\pm$0.266 & 0.738$\pm$0.440 & 0.146$\pm$0.076 & 0.223$\pm$0.099 & 0.274$\pm$0.120 \\
Chen WRN & \textbf{0.575$\pm$0.265} & \textbf{0.746$\pm$0.436} & 0.145$\pm$0.076 & 0.221$\pm$0.099 & 0.271$\pm$0.120 \\
\midrule
\multicolumn{6}{@{}l}{\emph{Grad-CAM}} \\
Standard R50 & 0.409$\pm$0.335 & 0.499$\pm$0.500 & 0.125$\pm$0.107 & 0.205$\pm$0.138 & 0.263$\pm$0.155 \\
Wong & \textbf{0.610$\pm$0.316} & 0.699$\pm$0.459 & 0.181$\pm$0.120 & 0.279$\pm$0.149 & 0.336$\pm$0.163 \\
Engstrom & 0.562$\pm$0.285 & 0.696$\pm$0.460 & 0.184$\pm$0.118 & 0.281$\pm$0.144 & 0.340$\pm$0.159 \\
Salman R50 & 0.562$\pm$0.282 & \textbf{0.709$\pm$0.454} & \textbf{0.192$\pm$0.122} & \textbf{0.293$\pm$0.146} & \textbf{0.353$\pm$0.160} \\
Salman WRN & 0.574$\pm$0.288 & 0.691$\pm$0.462 & 0.188$\pm$0.118 & 0.286$\pm$0.142 & 0.345$\pm$0.157 \\
Chen WRN & 0.585$\pm$0.313 & 0.661$\pm$0.473 & 0.177$\pm$0.118 & 0.271$\pm$0.141 & 0.326$\pm$0.154 \\
\midrule
\multicolumn{6}{@{}l}{\emph{Occlusion}} \\
Standard R50 & 0.433$\pm$0.341 & 0.516$\pm$0.500 & 0.119$\pm$0.095 & 0.190$\pm$0.120 & 0.240$\pm$0.140 \\
Wong & 0.479$\pm$0.328 & 0.576$\pm$0.494 & 0.141$\pm$0.116 & 0.217$\pm$0.149 & 0.264$\pm$0.167 \\
Engstrom & 0.498$\pm$0.323 & \textbf{0.623$\pm$0.485} & \textbf{0.150$\pm$0.117} & 0.223$\pm$0.144 & 0.267$\pm$0.162 \\
Salman R50 & 0.494$\pm$0.321 & 0.606$\pm$0.489 & \textbf{0.150$\pm$0.117} & \textbf{0.224$\pm$0.145} & \textbf{0.268$\pm$0.162} \\
Salman WRN & 0.494$\pm$0.321 & 0.612$\pm$0.487 & 0.147$\pm$0.114 & 0.216$\pm$0.140 & 0.260$\pm$0.157 \\
Chen WRN & \textbf{0.502$\pm$0.324} & 0.603$\pm$0.489 & 0.147$\pm$0.113 & 0.215$\pm$0.138 & 0.258$\pm$0.156 \\
\bottomrule
\end{tabular}
\end{table}

\section{Additional attribution examples}\label{app:visual}
\begin{figure}[tbp]
\centering
\includegraphics[width=\textwidth]{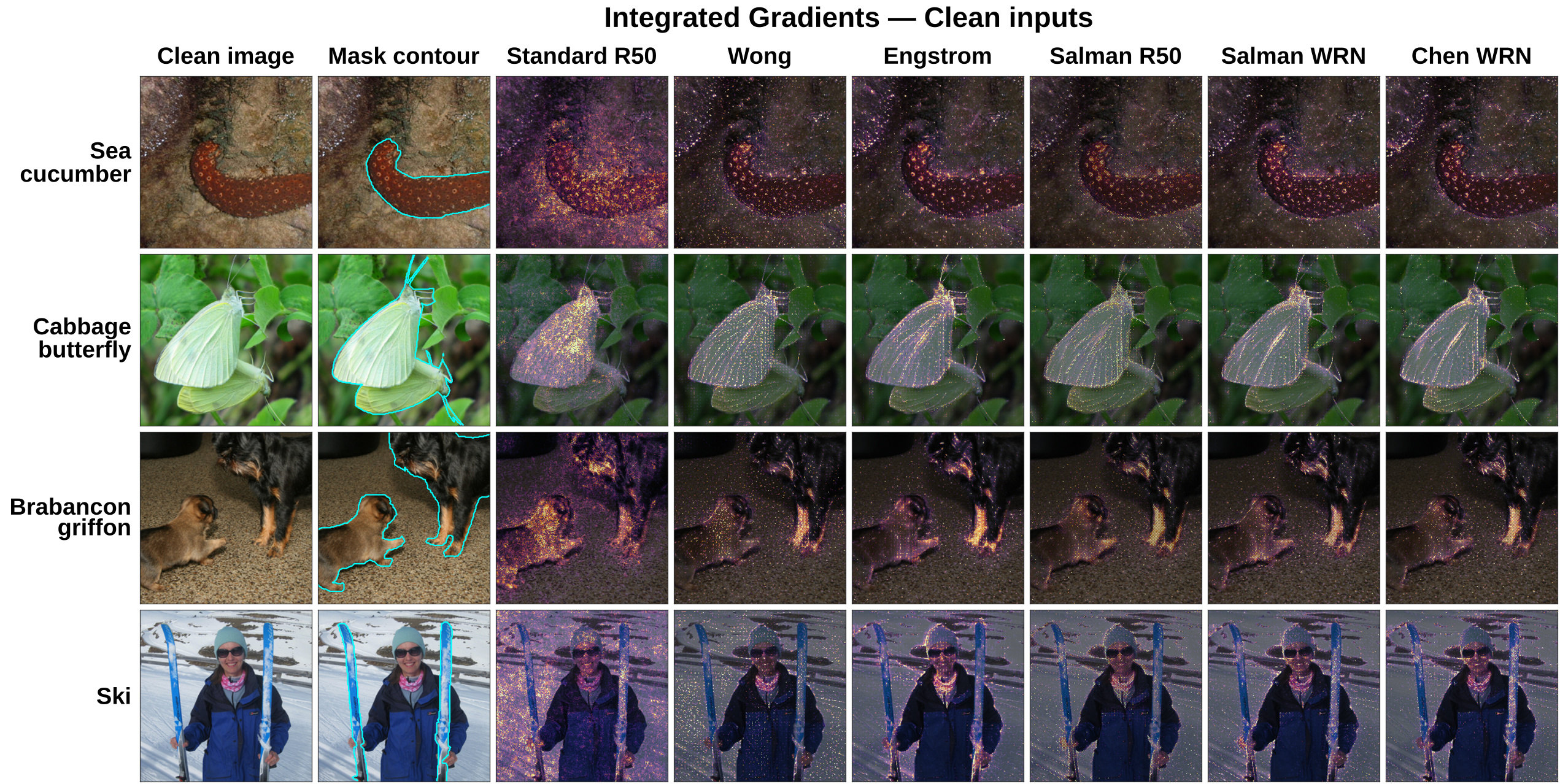}
\caption{Integrated Gradients attributions for clean inputs. The columns show the clean reference
image, the ground-truth segmentation contour, and the attribution overlays for Standard R50, Wong,
Engstrom, Salman R50, Salman WRN, and Chen WRN. Rows show sea cucumber,
cabbage butterfly, Brabancon griffon, and ski. Attribution maps are independently normalized for display.}
\label{fig:qual-ig-clean}
\end{figure}

\begin{figure}[tbp]
\centering
\includegraphics[width=\textwidth]{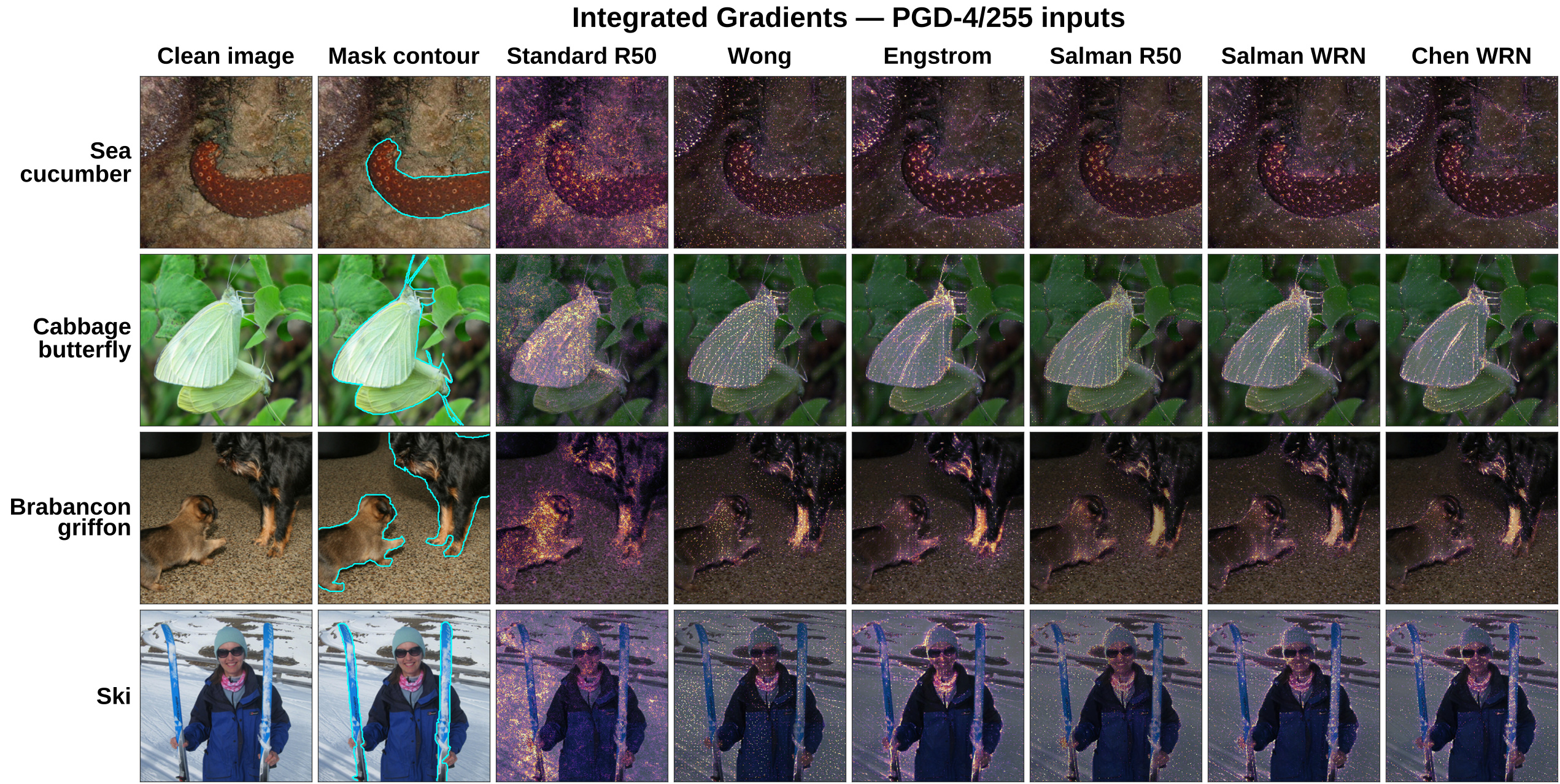}
\caption{Integrated Gradients attributions computed from model-specific PGD-\(4/255\) inputs.
The first two columns retain the clean reference image and ground-truth contour; each model's
attribution overlay is displayed on its corresponding attacked input. Model-specific adversarial
inputs need not be pixel-identical.}
\label{fig:qual-ig-pgd4}
\end{figure}

\begin{figure}[tbp]
\centering
\includegraphics[width=\textwidth]{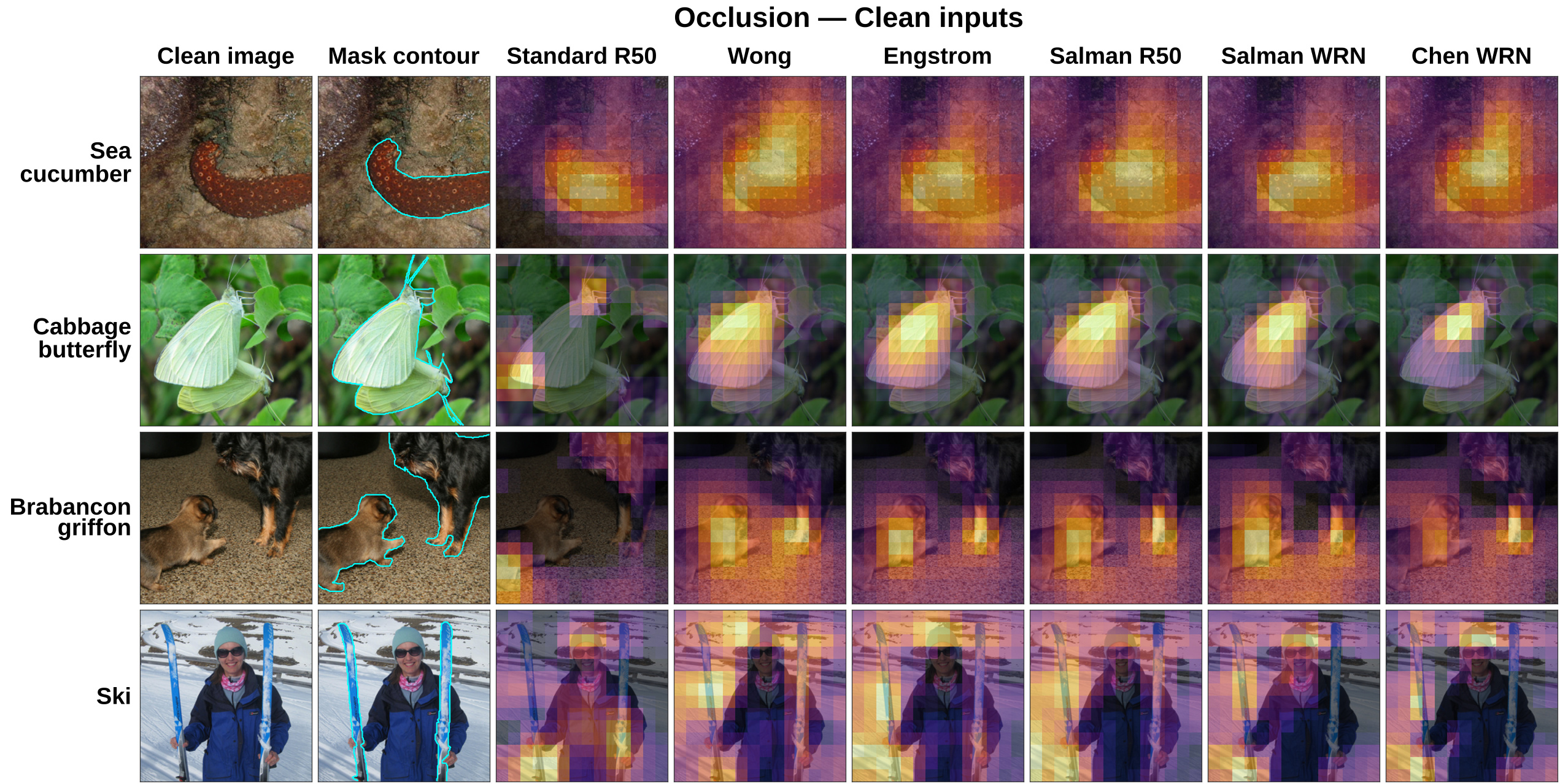}
\caption{Occlusion attributions for clean inputs, using the same six models, reference images,
segmentation contours, and row ordering as Fig.~\ref{fig:qual-ig-clean}.}
\label{fig:qual-occlusion-clean}
\end{figure}

\begin{figure}[tbp]
\centering
\includegraphics[width=\textwidth]{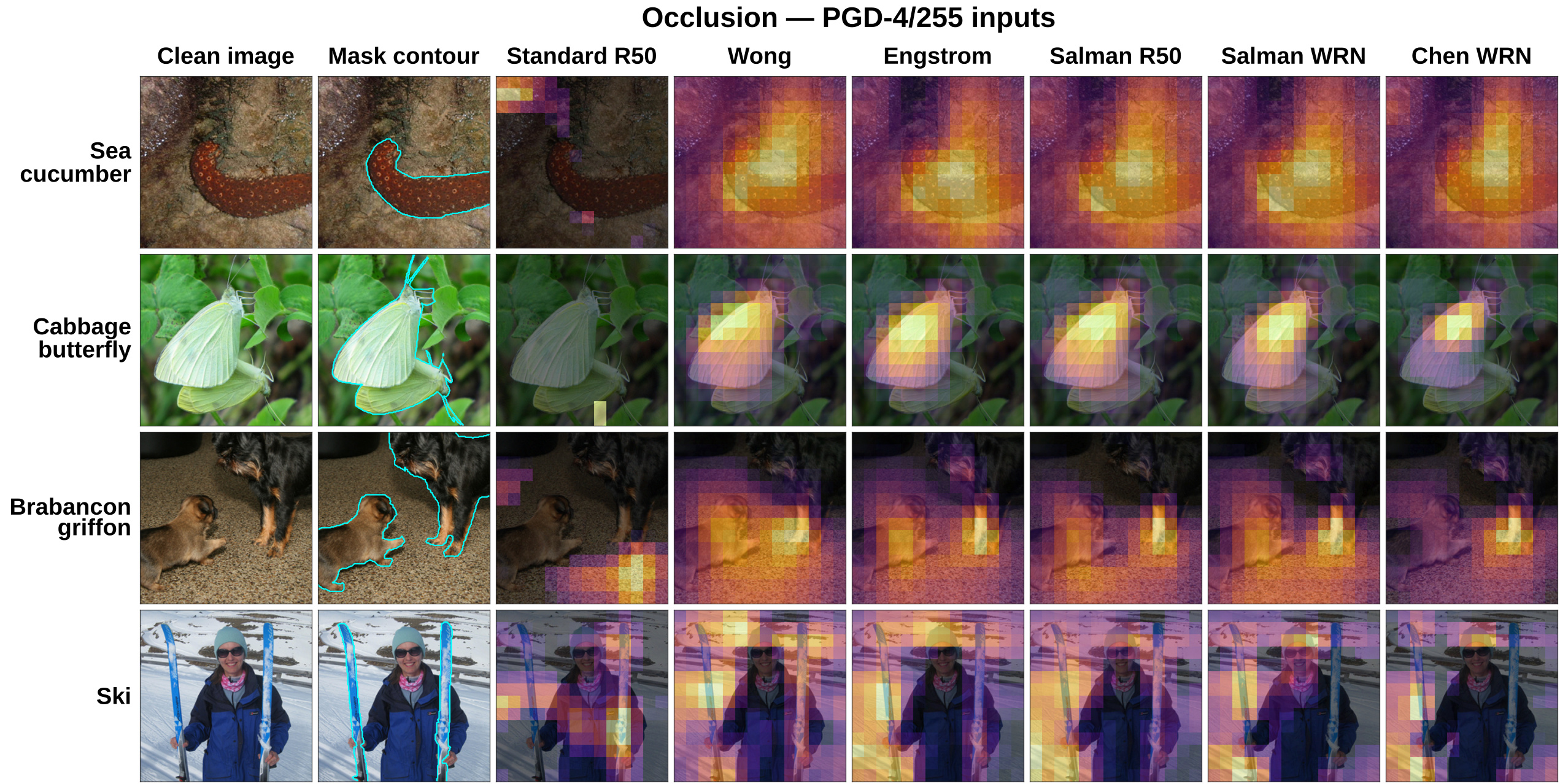}
\caption{Occlusion attributions computed from model-specific PGD-\(4/255\) inputs. The reference
images, contours, model order, and row order are the same as in Fig.~\ref{fig:qual-ig-pgd4}.}
\label{fig:qual-occlusion-pgd4}
\end{figure}

Figures~\ref{fig:qual-ig-clean}--\ref{fig:qual-occlusion-pgd4} use the same images and model order as the Grad-CAM panels. Four examples limit visual generalization. The quantitative comparisons cover all 300 categories.

For the robust models, IG highlights fine details such as the markings of the sea cucumber, the wing veins of the butterfly and the legs of the larger dog. The block structure of Occlusion reflects its window and stride. In the ski image, both methods assign most of their attribution to regions outside the skis. These examples illustrate how contextual regions can receive attribution even when a map also highlights the object.


\end{document}